\documentclass[lettersize,journal]{IEEEtran}
\usepackage{amsmath,amsfonts}
\usepackage{array}
\usepackage[caption=false,font=normalsize,labelfont=sf,textfont=sf]{subfig}
\usepackage{textcomp}
\usepackage{stfloats}
\usepackage{url}
\usepackage{verbatim}
\usepackage{graphicx}
\usepackage{cite}
\usepackage{dsserif}
\usepackage{amsmath}
\usepackage{amssymb}
\usepackage{amsthm}
\usepackage{mathrsfs}
\usepackage{bm}
\usepackage{enumitem}
\usepackage{multirow}
\usepackage{url}
\usepackage{multirow}
\usepackage{amsfonts}
\usepackage{pifont}
\usepackage[accsupp]{axessibility}
\usepackage{algorithm}
\usepackage{algpseudocode}
\usepackage{color}
\usepackage{booktabs}
\usepackage{adjustbox}

\newcommand{\examplex}{\bm{x}}

\usepackage{pifont}
\newcommand{\cmark}{\ding{51}}
\newcommand{\xmark}{\ding{55}}

\usepackage{graphicx}

\begin{document}

\title{Selective Prototypical Alignment with Negative Mixup for Multi-Positive and Unlabeled Learning}

\author{Botai Yuan, Chen Gong,~\IEEEmembership{Senior Member,~IEEE,} Dacheng Tao,~\IEEEmembership{Fellow,~IEEE,} Jie Yang,~\IEEEmembership{Senior Member,~IEEE}

\thanks{This research is supported by NSF of China (Nos: 62376153, 62336003, 12371510), and the National Research Foundation, Singapore, and the CyberSG R\&D Programme Office (“CRPO”), under the National Cybersecurity R\&D Programme (“NCRP”), RIE2025 NCRP Funding Initiative (Award CRPO-GC1-NTU-002).}
\thanks{B. Yuan, C. Gong, and J. Yang are with the Institute of Image Processing and Pattern Recognition, School of Automation and Intelligent Sensing, Shanghai Jiao Tong University, Shanghai 200240, China. (e-mail: yuan\_botai@sjtu.edu.cn, chen.gong@sjtu.edu.cn, jieyang@sjtu.edu.cn).}
\thanks{D. Tao is with the College of Computing and Data Science, Nanyang Technological University, Singapore. (e-mail: dacheng.tao@gmail.com).}
\thanks{Corresponding authors: J. Yang, C. Gong, and D. Tao.}}

\markboth{Journal of \LaTeX\ Class Files,~Vol.~14, No.~8, August~2021}%
{Shell \MakeLowercase{\textit{et al.}}: A Sample Article Using IEEEtran.cls for IEEE Journals}


\maketitle

\begin{abstract}
Multi-Positive and Unlabeled (MPU) learning aims to train
a multi-class classifier using labeled examples from
multiple positive classes and unlabeled examples from
either positive classes or an unknown negative class.
Existing methods typically construct risk estimators that
treat unlabeled examples as weighted negatives. However,
this strategy introduces conflicting supervision for
unlabeled positive examples and hinders the learning of
discriminative representations, resulting in imperfect decision boundaries. To address these problems,
we propose a novel algorithm termed ``Selective
Prototypical Alignment with Negative Mixup'' (SPA-Mix) for
Multi-Positive and Unlabeled Learning, which
jointly discovers reliable negative supervision and learns
discriminative representations without requiring the
ground-truth class prior. First, to construct informative negative supervision,
a dynamic negative bank progressively identifies and stores
high-confidence negative candidates from unlabeled data.
Since these mined examples are typically easy negatives,
we further introduce a negative mixup strategy that
interpolates them with labeled positives while retaining
the negative class as the training target, thereby
extending negative supervision toward the decision
boundary and helping to mitigate the boundary bias
induced by training only on easy negatives.
Second, to learn discriminative representations, selective
prototypical alignment pulls supervised anchors and
confident unlabeled examples toward their corresponding
class prototypes while avoiding unreliable attraction based
on uncertain pseudo-labels, thereby promoting intra-class compactness
and inter-class separability. Extensive experiments on five benchmarks demonstrate that SPA-Mix consistently
outperforms representative MPU and open-set
semi-supervised learning methods, while ablation studies
and design analyses support the effectiveness of its
components.
\end{abstract}

\section{Introduction}
Positive and Unlabeled (PU) learning~\cite{DBLP:conf/icml/PlessisNS15,DBLP:journals/tnn/GongLYT19,DBLP:journals/pami/GongSLZYT21,DBLP:journals/pami/GongWLHYYT22,DBLP:conf/ecml/LiL05,DBLP:journals/pami/SansoneNZ19,DBLP:conf/ijcai/ShiPYG18,shunxiang2023building} aims to train a suitable classifier using only a set of positive data and unlabeled data. This learning scenario naturally arises in many real-world applications such as disease diagnosis~\cite{DBLP:conf/icml/ChenCCYG0W20,DBLP:journals/tmi/ZhouGWPHQ25}, hyperspectral image classification~\cite{DBLP:journals/tgrs/LiGE11}, anomaly detection~\cite{DBLP:journals/tmm/ZhangWMTY19}, etc. Over the past decade, significant progress has been made in developing robust algorithms for binary PU learning~\cite{DBLP:journals/tnn/YuanGTY25,DBLP:conf/cvpr/ZhaoXJWH22,DBLP:journals/pami/JiangXZYWCH23}. However, traditional PU methods are inherently restricted to binary classification and are not easy to adapt to the multi-class scenarios which are more prevalent in practical applications. 

\begin{figure}[!t]
    \centering
    \includegraphics[width=\columnwidth]{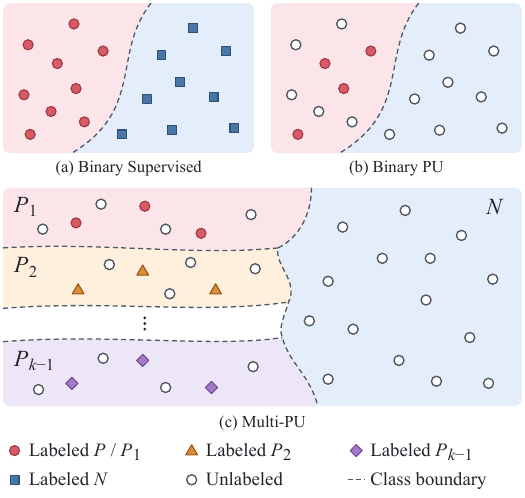}
\caption{Illustration of three learning settings:
(a) binary supervised learning,
(b) binary Positive and Unlabeled (PU) learning, and
(c) Multi-Positive and Unlabeled (MPU) learning.
In (a), all examples are labeled.
In (b), only a subset of positive examples is labeled,
while the unlabeled pool contains examples from both classes.
In (c), labeled examples are available from each of the
$k-1$ positive classes, while the unlabeled pool contains
examples from all $k$ classes.}
    \label{fig:pu_settings}
\end{figure}

In real-world settings, the positive data often consist of multiple semantic categories. For example, in email spam detection systems, spam emails can be regarded as positive examples, while ham emails constitute the negative class. As spam is a broad category encompassing various types such as phishing, marketing, and scams, the positive data naturally form multiple semantic classes. This setting gives rise to Multi-Positive and Unlabeled (MPU) learning~\cite{DBLP:conf/ijcai/XuX0T17, DBLP:conf/icdm/ShuLY020, DBLP:conf/wsdm/Li0YX25}, which aims to learn a multi-class classifier with labeled examples from multiple positive classes, and the unlabeled examples from either positive classes or an unknown negative class. Figure~\ref{fig:pu_settings} illustrates
the differences among binary supervised learning, binary
PU learning, and MPU learning.

Compared with binary PU learning, MPU learning imposes
additional requirements on the learned representations.
While binary PU learning only requires separating positive
examples from negative ones, MPU learning must additionally
distinguish among multiple positive classes. The challenge
is therefore to preserve inter-positive discriminability
while learning to separate positive examples and negative examples
without labeled negative supervision. Existing MPU methods~\cite{DBLP:conf/ijcai/XuX0T17,
DBLP:conf/icdm/ShuLY020, DBLP:conf/wsdm/Li0YX25}
largely extend risk-estimation techniques from binary PU
learning by constructing biased or unbiased risk estimators
to handle the absence of labeled negative examples. Although these approaches provide a
principled framework for learning under incomplete
supervision, risk estimation alone does not ensure that
the learned representations adequately capture both
positive-negative and inter-positive distinctions. Consequently, effective
MPU learning needs to simultaneously address two closely related challenges:
1) identifying reliable negative examples from unlabeled
data containing multiple positive classes; and
2) learning discriminative representations that preserve
both positive-negative and inter-positive separability.

To this end, we propose a novel MPU learning algorithm dubbed ``\textbf{S}elective \textbf{P}rototypical \textbf{A}lignment with Negative \textbf{Mix}up'' (termed ``SPA-Mix'') for Multi-Positive and Unlabeled Learning, which can progressively identify negative supervision from unlabeled data while preserving discriminability among all classes. To address the first challenge, we introduce a dynamic
negative bank to progressively identify reliable negative
examples from the unlabeled set. At each iteration, we
estimate the probability of each unlabeled example belonging
to the negative class and select those with the highest
predicted probabilities. The selected examples are stored
in a First-In-First-Out (FIFO) queue and assigned the
negative-class label to provide explicit negative supervision
for classifier training. However, we observe that these high-confidence examples often reside far from the decision boundary. Solely relying on these easy negatives can cause the boundary to bias toward the negative side (see Figure~\ref{fig:negative mixup}). To address this issue, we further propose a negative
mixup strategy that interpolates mined high-confidence
negatives with labeled positive examples while retaining
the negative class as the training target. By introducing
positive information into the mined negative examples,
negative mixup extends negative supervision toward the
decision boundary, thereby encouraging the classifier
to correct the boundary bias induced by training only
on easy negatives. For the second challenge of enhancing the discriminability of learned representations, we further propose a selective prototypical alignment module to pull both labeled positives and high-confidence unlabeled examples toward their corresponding prototypes, thereby encouraging compact intra-class representations and accurate inter-class boundaries, while avoiding error propagation from uncertain unlabeled data. Through the above design, our method is able to simultaneously discover reliable negative supervision from unlabeled data and learn accurate decision boundaries among all classes. 

The experimental results on various MPU benchmarks demonstrate that our SPA-Mix yields superior performance to existing typical MPU learning approaches. For example, our method achieves error reductions of 7.20 percentage points on CIFAR-10~\cite{krizhevsky2009learning} and 14.26 percentage points on Tiny-ImageNet~\cite{le2015tiny} when compared with the existing top-level MPU methods.

\section{Related Work}
In this section, we first review representative methods
for binary PU learning. We then
discuss how existing MPU methods extend the risk-estimation
framework to multiple positive classes and highlight their
limitations in learning discriminative representations.

\subsection{Traditional Binary Positive and Unlabeled Learning}
Positive and Unlabeled (PU) learning is proposed for the setting where only positive and unlabeled data are accessible for training, and the unlabeled
data include both positive and negative examples~\cite{DBLP:conf/nips/PlessisNS14, DBLP:conf/nips/LiDWLQG25,DBLP:conf/emnlp/JungW24,DBLP:conf/nips/HammoudehL20}, but their labels are unknown before training. Existing PU learning methods can be broadly categorized into two-step approaches~\cite{DBLP:conf/icml/LiuLYL02, DBLP:journals/tkde/YuHC04} and cost-sensitive approaches~\cite{DBLP:conf/nips/PlessisNS14, DBLP:conf/icml/PlessisNS15, DBLP:conf/nips/KiryoNPS17}. Two-step methods first attempt to identify a set of reliable negative examples from the unlabeled data, and then apply standard supervised or semi-supervised learning using the labeled positives and the selected negatives. These methods differ mainly in how reliable negatives are identified. For example, PUbN~\cite{DBLP:conf/icml/HsiehNS19} pretrained a model to recognize some reliable negative examples, and then combined positive risk, negative risk, and unlabeled risk to train the final classifier. Graph-based methods~\cite{DBLP:journals/isci/CarnevaliRML21} assigned unlabeled data a pseudo label according to the distance between examples on a graph. HolisticPU~\cite{DBLP:conf/nips/WangWGLC23} assigned pseudo-labels to unlabeled examples by identifying the unique predictive trend of each example.

Two-step strategies are inherently sensitive to early-stage errors, as misidentified negatives may introduce bias into subsequent classifier training. To overcome this issue, a more prevalent line of research formulates PU learning as a cost-sensitive risk minimization problem, which attempts to construct an unbiased or biased risk estimator by assigning the data points with different importance weights. Since the first unbiased PU (uPU) risk estimator~\cite{DBLP:conf/nips/PlessisNS14} was proposed, numerous works have been done to further enhance the performance~\cite{DBLP:conf/nips/KiryoNPS17, DBLP:conf/cvpr/ZhaoXJWH22}. When applied to flexible deep neural networks, the uPU risk estimator may become negative, leading to degraded performance. To address this issue, the non-negative PU (nnPU)~\cite{DBLP:conf/nips/KiryoNPS17} risk estimator was proposed to prevent risk overfitting by constraining the empirical risk to be non-negative. Loss Decomposition and Centroid Estimation (LDCE)~\cite{DBLP:journals/pami/GongSLZYT21} decomposed the loss of contaminated negative examples into label-independent and label-dependent components, such that only the latter is affected by label noise. Dist-PU~\cite{DBLP:conf/cvpr/ZhaoXJWH22} further improves robustness by enforcing consistency between the predicted label distribution and the known class prior, yielding strong empirical results. Most of the aforementioned methods rely on the instance-independent labeling assumption, under which the probability of a positive example being labeled is assumed to be independent of its feature representation. To relax this assumption, instance-dependent PU learning approaches have been proposed, which explicitly model the dependency between labeling mechanisms and example features. Representative methods include “Learning from Positive and Unlabeled Data with a Selection Bias” (PUSB)~\cite{DBLP:conf/iclr/KatoTH19} and “Labeling Bias
Estimation” (LBE)~\cite{DBLP:journals/pami/GongWLHYYT22}. More recently, “Weighted Contrastive Learning with Hard Negative Mining” (WConPU)~\cite{DBLP:journals/tnn/YuanGTY25} incorporated weighted contrastive learning into the PU learning framework to enhance feature representations under positive-unlabeled supervision.

\begin{figure*}[!t]
  \centering
  \setlength{\belowcaptionskip}{-5mm}
  \includegraphics[width=0.9\linewidth]{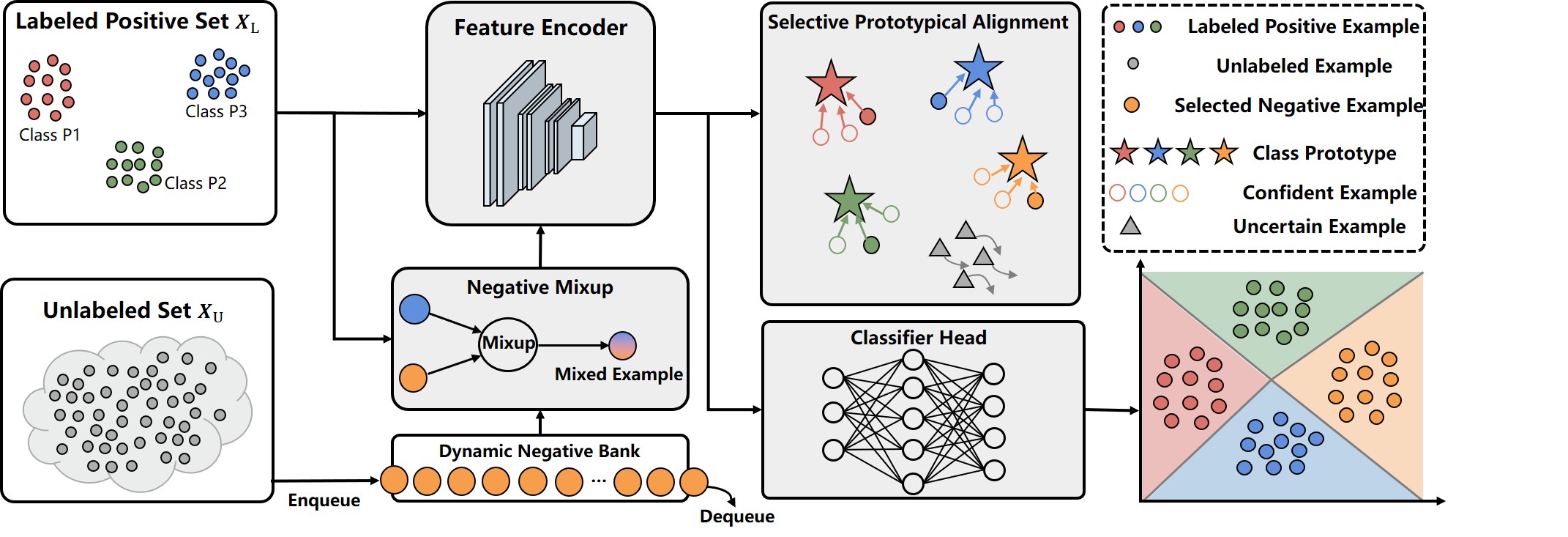}
  \vspace{-0.3cm}
  \caption{Pipeline of SPA-Mix. Given labeled positive set $X_{\text{L}}$ and unlabeled set $X_{\text{U}}$, both sets are first processed by a shared feature encoder to obtain latent representations. For unlabeled examples, positive scores are calculated to identify high-confidence negative examples, which are stored in a dynamic negative bank using a FIFO strategy. To alleviate the boundary bias induced by easy negatives,
the negative mixup module interpolates selected negative
examples with labeled positive examples while retaining
the negative class as the training target, thereby
extending negative supervision toward the decision
boundary. The high-confidence unlabeled examples, together with labeled positive examples, are then leveraged by the selective prototypical alignment module, where examples are pulled toward their corresponding class prototypes to encourage compact intra-class representations and clear inter-class boundaries, while uncertain examples are excluded to prevent error propagation. The classifier head and representation learning modules are optimized jointly in an iterative manner, enabling SPA-Mix to progressively discover reliable negative supervision and learn discriminative representations for multi-positive and unlabeled learning.}
  \label{framework}
\end{figure*}
\subsection{Multi-Positive and Unlabeled Learning}
Multi-Positive and Unlabeled (MPU) learning extends classical PU learning to the multi-class setting, where labeled examples are available from multiple positive classes, while the unlabeled data may originate from both positive classes and an unknown negative class. Existing MPU learning methods predominantly follow the risk-estimation paradigm, extending binary PU learning by constructing biased or unbiased empirical risk estimators for multi-class settings. mPU~\cite{DBLP:conf/ijcai/XuX0T17} is the first work on MPU learning, which proposed an unbiased risk estimator to learn from labeled and unlabeled data and provided generalization error bound. However, AREA~\cite{DBLP:conf/icdm/ShuLY020} revealed that the mPU risk estimator is not lower bounded and may even become negative as the models become more flexible, which can lead to overfitting. To address this issue, AREA proposed a bounded risk estimator and established consistency and convergence guarantees. More recently, ESA~\cite{DBLP:conf/wsdm/Li0YX25} advanced the risk-estimation framework by introducing an example selection strategy for MPU learning. Instead of solely modifying the risk formulation, ESA employed an example sieve mechanism that selectively removes training instances with small loss values based on a carefully designed criterion. By constructing a biased but consistent risk estimator on the sieved data, ESA provided theoretical guarantees on consistency and generalization, and demonstrated improved empirical performance.

However, despite these advances, existing MPU learning methods often suffer from insufficient inter-class discriminability. By implicitly treating unlabeled data as weighted negatives, these methods introduce contradictory supervisory signals when the unlabeled set contains positive examples from multiple categories. Such conflicting supervision can blur class-specific representations and hinder the formation of accurate decision boundaries. 


\section{Problem Setting}
We consider the MPU learning problem, which generalizes classical PU learning to multi-class classification. Let $\mathcal{X}\!\subseteq\!\mathbb{R}^{d}$ ($d$ denotes the dimension of data) and $\mathcal{Y} = \left\{1, 2, ...,k\right\}$ be the input feature space and output label space, respectively. The first $k-1$ classes
are regarded as positive while the $k$-th class is negative. In
the MPU problem of interest, we assume that the labeled data
are sampled from $k-1$ positive classes and the unlabeled
data could be from either positive classes or the negative class. The labeled positive set $X_{\text{L}}$ and unlabeled set $X_{\text{U}}$ are given as:
\begin{align}
    X_{\text{L}} = & \left\{ \left(\examplex_l, y_l\right) \right\}_{l=1}^{n_{\mathrm{l}}}, 
    \label{eq:dist_lp} \\
    X_{\text{U}} = & \left\{ \examplex_u \right\}_{u=1}^{n_{\mathrm{u}}} , \label{eq:dist_u}
\end{align}
where $n_{\mathrm{l}}$ and $n_{\mathrm{u}}$ represent the number of labeled and unlabeled examples, respectively. The aim of MPU learning is to learn a feature encoder 
$\mathcal{F}:\mathcal{X}\rightarrow\mathbb{R}^d$ and a classifier head 
$\mathcal{C}:\mathbb{R}^d\rightarrow\mathbb{R}^k$ using the training set 
$X_{\mathrm{PU}} = X_{\mathrm{L}} \cup X_{\mathrm{U}}$, such that the example $\bm{x}_i$ can obtain the correct label $\hat{y}_i=\arg\max_{j\in\{1,2,...,k\}} \mathcal{{C}}^j(\mathcal{F}(\bm{x}_i))$.

\section{Methodology}

In this section, we describe our proposed SPA-Mix framework
in detail (see Figure~\ref{framework}), which aims to simultaneously discover reliable negative supervision from unlabeled data and learn discriminative representations among multiple classes. To achieve this goal, SPA-Mix is composed of several carefully designed components, each of which addresses a specific challenge in the MPU setting. We first introduce a dynamic negative bank to progressively identify and store high-confidence negative examples from unlabeled data, which is followed by a negative mixup strategy to correct the boundary bias induced by easy negatives. To further exploit unlabeled examples beyond those stored in the negative bank, we then present a debiased unsupervised loss that selectively exploits reliable supervision signals from unlabeled examples. Finally, we propose a selective prototypical alignment module to align labeled positives and reliable unlabeled examples toward their corresponding class prototypes, thereby learning compact and well-separated data representations.

\subsection{Supervised Learning on Labeled Positive Examples}
For the labeled positive set $X_{\text{L}} =  \left\{ \left(\examplex_l, y_l\right) \right\}_{l=1}^{n_{\mathrm{l}}}$, we employ a standard cross-entropy loss to supervise the classifier on known positive classes. This supervision stabilizes early-stage training and provides stable prediction scores that are later leveraged for negative example selection. Given a mini-batch of $b$ labeled positive examples  $\mathcal{B}_{\mathrm{L}}=\{\left(\bm{x}_i, y_i\right)\}_{i=1}^b\subset X_{\text{L}}$, the supervised loss on labeled positive examples $\mathcal{L}_{\mathrm{sup}}^{\mathrm{P}}$ is given as:
\begin{equation}
    \mathcal{L}_{\mathrm{sup}}^{\mathrm{P}}=\frac{1}{b}\sum_{i=1}^{b} \mathcal{H}(y_i, \mathcal{C}(\mathcal{F}(\mathcal{A}^w(\bm{x}_i)))),
    \label{eq:sup_p}
\end{equation}
where $\mathcal{A}^w(\cdot)$ denotes a weak augmentation operator (\textit{e.g.,} random crop and horizontal flip), and $\mathcal{H}(\cdot, \cdot)$ denotes the cross-entropy loss. We emphasize that this loss alone is insufficient to address the challenges of MPU learning, as it does not exploit unlabeled data nor handle the presence of an unknown negative class. Therefore, additional mechanisms are required to identify reliable negative supervision and enhance representation discriminability, as introduced in the following subsections.

\subsection{Dynamic Negative Bank}
As one of the core challenges in MPU learning lies in identifying negative examples from the unlabeled set that contains a mixture of examples from multiple positive classes and an unknown negative class, we introduce a dynamic negative bank that progressively mines reliable negative supervision from unlabeled data during training.

Specifically, let
$\bm{p}(\bm{x}^{u})
=\operatorname{softmax}
(\mathcal{C}(\mathcal{F}(\bm{x}^{u})))$
denote the prediction probability vector for an unlabeled
example $\bm{x}^{u}\in{X}_\mathrm{U}$.
We define its positive score as the total probability
assigned to all positive classes:
\begin{equation}
s(\bm{x}^{u})
=
\sum_{j=1}^{k-1}p_j(\bm{x}^{u}),
\label{eq:positive_score}
\end{equation}
where $p_j(\bm{x}^{u})$ denotes the predicted
probability of class $j$. A lower positive score corresponds
to a higher probability of belonging to the
negative class.


Next we select negative examples based on their positive scores predicted by the classifier. Specifically, given a mini-batch of unlabeled examples, we rank them according to their positive scores and select the bottom $K_m$ examples with the smallest positive scores to form negative candidates. We set $K_m$ to be relatively small, which ensures that only unlabeled examples with the lowest positive scores (indicating a high confidence of being negative) are selected. The selected examples are then inserted into the negative bank $\mathcal{D}_m=\{\left(\bm{x}_i,y_i=k\right)\}_{i=1}^{m}$, where $m$ indicates the size of the negative bank. The negative bank $\mathcal{D}_m$ is maintained as a First-In-First-Out (FIFO) queue. As training proceeds, newly selected negative candidates progressively replace outdated ones, allowing the negative bank to adapt to the evolving classifier predictions and preventing the accumulation of early-stage noisy negatives. The reliability of the selected negative examples is
empirically evaluated in Section~\ref{sec:bank_purity}.

The negative bank provides explicit negative supervision for classifier training. Given a mini-batch of negative examples $\mathcal{B}_m=\{\left(\bm{x}_i, y_i=k\right)\}_{i=1}^b \subset \mathcal{D}_m$ sampled from the negative bank,
we apply a standard cross-entropy loss to compute the negative supervision loss $\mathcal{L}_{\mathrm{sup}}^{\mathrm{N}}$, which is given as:
\begin{equation}
\mathcal{L}_{\mathrm{sup}}^{\mathrm{N}}
=
\frac{1}{b}
\sum_{i=1}^b
\mathcal{H}\!\left(
k,\,
\mathcal{C}\!\left(\mathcal{F}(\mathcal{A}^w(\bm{x}_i))\right)
\right).
\label{eq:sup_n}
\end{equation}

\begin{figure}[!t]
  \centering
  \setlength{\belowcaptionskip}{-5mm}
  \includegraphics[width=1\linewidth]{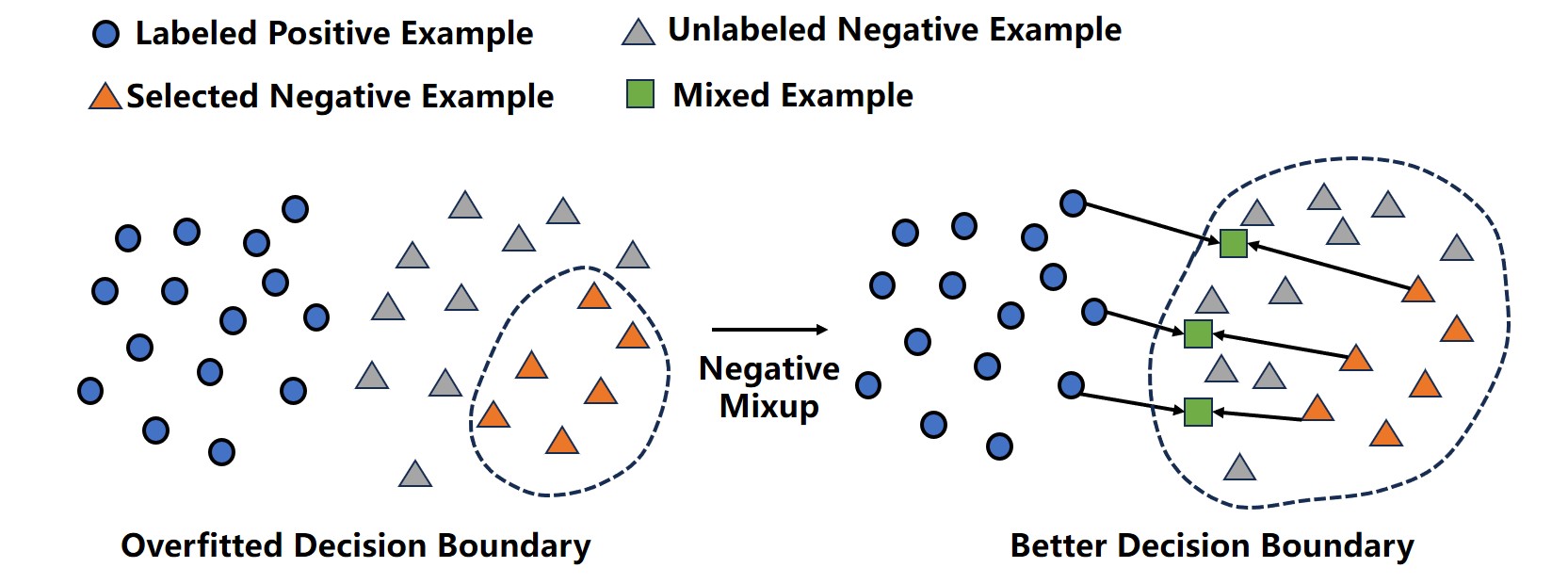}
  \caption{Illustration of the effect of negative mixup in mitigating decision boundary bias induced by mined easy negatives. \textbf{Left}: When training relies solely on high-confidence mined negatives (orange triangles), which are typically far from the decision boundary, the classifier tends to overfit to these easy negatives, resulting in biased decision boundaries. \textbf{Right}: Negative mixup interpolates labeled
positive examples (blue circles) with mined negatives
(orange triangles) and assigns the negative class as
the training target for the resulting mixed examples
(green squares). This extends negative supervision
toward the decision boundary, thereby encouraging the
classifier to refine the biased decision boundary.}
  \label{fig:negative mixup}
\end{figure}

\subsection{Negative Mixup}
Although the proposed dynamic negative bank provides explicit negative supervision, 
the negative examples mined by the bank are typically easy negatives that lie far from the decision boundary. 
Relying solely on such negatives may bias the classifier toward the negative side and result in suboptimal decision boundaries (see Figure~\ref{fig:negative mixup}).

To mitigate this boundary bias, we propose a negative
mixup strategy that interpolates labeled positive examples
with high-confidence negative examples sampled from the
dynamic negative bank. Let
$\mathcal{B}_{L}=\{(\bm{x}_i^p,y_i^p)\}_{i=1}^{b}$ denote a
mini-batch of labeled positive examples and
$\mathcal{B}_{m}=\{(\bm{x}_i^n,k)\}_{i=1}^{b}$ denote a mini-batch of negative examples sampled from the negative bank. We randomly pair each example sampled from the negative bank with a labeled positive example. For the $i$-th pair,
we draw an interpolation coefficient
$\lambda_i\sim\mathrm{Beta}(\alpha,\alpha)$ and define
$\bar{\lambda}_i=\max(\lambda_i,1-\lambda_i)$, such that
$\bar{\lambda}_i\geq 0.5$. The synthesized example and its
training target are given by
\begin{equation}
\bm{\widetilde{x}}_i =
\bar{\lambda}_i \mathcal{A}^{w}(\bm{x}_i^n)
+(1-\bar{\lambda}_i)\mathcal{A}^{w}(\bm{x}_i^p),
\qquad
\widetilde{y}_i=k.
\label{eq:negative_mixup_samples}
\end{equation}

Our negative mixup differs from conventional Mixup in two
key aspects. First, conventional Mixup interpolates both
the input examples and their labels, whereas we directly
assign the hard negative label $k$ to each synthesized
example, i.e., $\widetilde{y}_i=k$. Second, we constrain the mixing coefficient by $\bar{\lambda}_i\geq0.5$, ensuring that the negative example contributes no less than its positive counterpart. This negative-dominant interpolation
helps reduce the label ambiguity associated with assigning
a hard negative label to the synthesized example. Together, these two designs extend negative supervision
toward the decision boundary, thereby helping to mitigate
the boundary bias induced by training only on easy
negatives. The effectiveness of our negative mixup design
is empirically evaluated in
Section~\ref{sec:negative_mixup_design}. The corresponding negative mixup loss is
defined as:
\begin{equation}
\mathcal{L}_{\mathrm{mix}}^{N}
=
\frac{1}{b}\sum_{i=1}^{b}
\mathcal{H}
\left(
k,\,
\mathcal{C}(\mathcal{F}(\bm{\widetilde{x}}_i))
\right).
\label{eq:l_mix}
\end{equation}
The negative mixup objective is activated only after the
negative bank contains a sufficient number of reliable
negative examples, thereby avoiding unstable interpolation
with noisy negatives during early training.


\subsection{Debiased Unsupervised Learning}

Although negative mixup provides informative supervision near
the positive-negative decision boundary, it only exploits the
small subset of unlabeled examples stored in the negative bank.
The remaining unlabeled data may still contain useful semantic
information from both positive classes and negative class. A
straightforward solution is to generate pseudo-labels for these
examples. However, previous work~\cite{DBLP:conf/cvpr/WangWLY22} has shown that pseudo-labels can become naturally imbalanced toward a subset
of easy classes, even when the labeled and unlabeled data are
carefully curated and class-balanced. Once these biased
pseudo-labels are reused as supervision, such imbalance phenomenon may be
progressively amplified, causing the easy classes to dominate
the subsequent training process. This issue is particularly
problematic in MPU learning, where biased pseudo-labels may
further suppress difficult positive classes or the initially
underrepresented negative class. We therefore introduce a
debiased unsupervised learning objective to obtain more
balanced and reliable supervision from the unlabeled data.

Specifically, our debiasing strategy consists of two
complementary components: debiased pseudo-label generation
on the weakly augmented view and debiased margin optimization
on the strongly augmented view.

Let $\mathcal{B}_{U}=\{\bm{x}_i^u\}_{i=1}^{b_u}$ denote a
mini-batch of unlabeled examples. For each $\bm{x}_i^u$, we
compute the classifier logits on its weakly and strongly
augmented views as
\begin{equation}
\bm{z}_i^w =
\mathcal{C}\left(\mathcal{F}\left(\mathcal{A}^{w}(\bm{x}_i^u)\right)\right),
\qquad
\bm{z}_i^s =
\mathcal{C}\left(\mathcal{F}\left(\mathcal{A}^{s}(\bm{x}_i^u)\right)\right),
\label{eq:augmented_logits}
\end{equation}
where $\mathcal{A}^{w}(\cdot)$ and $\mathcal{A}^{s}(\cdot)$
denote the weak and strong data augmentation operators,
respectively. The corresponding weak-view prediction is
$\bm{p}_i^w=\operatorname{softmax}(\bm{z}_i^w)$.

To estimate the evolving prediction bias of the model, we maintain
an exponential moving average of its marginal prediction
distribution, which leads to:
\begin{equation}
\widehat{\bm{q}}_t
=
\rho\widehat{\bm{q}}_{t-1}
+
(1-\rho)\frac{1}{b_u}
\sum_{i=1}^{b_u}\bm{p}_i^w,
\label{eq:marginal_ema}
\end{equation}
where $\rho\in[0,1)$ is the momentum coefficient and
$\widehat{\bm{q}}_0=\frac{1}{k}\bm{1}$. Note that
$\widehat{\bm{q}}_t$ estimates the model prediction marginal
rather than the ground-truth class prior.

\textbf{Debiased pseudo-label generation.}
Based on the estimated marginal prediction distribution
$\widehat{\bm{q}}_t$, we calibrate the weak-view logits to
compensate for the class-wise prediction bias:
\begin{equation}
\widetilde{\bm{z}}_i^w
=
\bm{z}_i^w
-
\gamma\log(\widehat{\bm{q}}_t),
\qquad
\widetilde{\bm{p}}_i^w
=
\operatorname{softmax}(\widetilde{\bm{z}}_i^w),
\label{eq:debiased_prediction}
\end{equation}
where $\gamma$ controls the debiasing strength. Subtracting the
log prediction marginal suppresses dominant classes while relatively enhancing under-predicted classes.

The debiased pseudo-label and its associated confidence are
then obtained as
\begin{equation}
\widehat{y}_i
=
\arg\max_{c\in\{1,\ldots,k\}}
\widetilde{p}_{i,c}^w,
\qquad
r_i
=
\max_{c\in\{1,\ldots,k\}}
\widetilde{p}_{i,c}^w.
\label{eq:pseudo_label}
\end{equation}
We retain the pseudo-label only when its confidence exceeds a
fixed threshold $\tau$, yielding the selection indicator
\begin{equation}
m_i=\mathbb{I}(r_i\geq\tau).
\label{eq:selection_indicator}
\end{equation}

\textbf{Debiased margin optimization.}
Debiasing pseudo-label generation alone does not explicitly
correct the class-dependent bias during classifier optimization.
We therefore introduce a complementary logit-adjusted
objective to calibrate the decision margins among different
classes. The
debiased margin loss $\mathcal{L}_{\mathrm{DML}}$ is defined as
\begin{equation}
\mathcal{L}_{\mathrm{DML}}
(\widehat{y}_i,\bm{z}_i^s)
=
-\log
\frac{
\exp\left(
z_{i,\widehat{y}_i}^{s}
+
\gamma\log(\widehat{q}_{t,\widehat{y}_i})
\right)
}{
\displaystyle
\sum_{c=1}^{k}
\exp\left(
z_{i,c}^{s}
+
\gamma\log(\widehat{q}_{t,c})
\right)
}.
\label{l_dml}
\end{equation}
For an under-predicted class with a small
$\widehat{q}_{t,c}$, this adjustment requires a larger
unadjusted logit margin to minimize the loss, thereby
preventing the classifier from being dominated by easy
classes.

Finally, the debiased unsupervised loss is formulated as
\begin{equation}
\mathcal{L}_{\mathrm{DU}}
=
\frac{1}{b_u}
\sum_{i=1}^{b_u}
m_i
\mathcal{L}_{\mathrm{DML}}
(\widehat{y}_i,\bm{z}_i^s).
\label{eq:l_du}
\end{equation}
In our implementation, $\mathcal{L}_{\mathrm{DU}}$ is activated only
after the negative bank contains sufficient reliable negative
examples, such that the classifier has acquired an initial
positive-negative decision boundary.

\subsection{Selective Prototypical Alignment}

Although the debiased unsupervised loss provides reliable
prediction-level supervision, it does not explicitly promote
intra-class compactness or inter-class separability in the
representation space. This issue is particularly critical in MPU learning because the positive data consist of multiple semantic classes. We
therefore introduce selective prototypical alignment (SPA) to
construct compact intra-class representations and separated
inter-class structures while avoiding erroneous alignment of
uncertain unlabeled examples.

\textbf{Prototype estimation.}
For an input $\bm{x}$, we denote its normalized
representation by
\begin{equation}
\bm{h}(\bm{x})
=
\frac{
\mathcal{F}(\mathcal{A}^{w}(\bm{x}))
}{
\left\|\mathcal{F}(\mathcal{A}^{w}(\bm{x}))\right\|_2
}.
\label{eq:normalized_representation}
\end{equation}

We maintain a prototype $\bm{\mu}_c$ for each class
$c\in\{1,\ldots,k\}$ to summarize its representative
features. The prototypes are updated by using labeled positive
examples, examples sampled from the negative bank, and confident unlabeled examples.
To incorporate newly available representations while
reducing fluctuations during training, we adopt a momentum
update:
\begin{equation}
\bm{\mu}_c
\leftarrow
\operatorname{Norm}
\left(
\beta\bm{\mu}_c
+
(1-\beta)\bm{h}(\bm{x}_i)
\right),
\label{eq:prototype update}
\end{equation}
where $\beta\in[0,1)$ is the momentum coefficient and
$\operatorname{Norm}(\cdot)$ denotes $\ell_2$ normalization.
The class index $c$ is determined by the ground-truth label
for labeled positives, the negative label $k$ for examples sampled from \(\mathcal{D}_m\), and the pseudo-label $\widehat{y}_i$ for
confident unlabeled examples satisfying $m_i=1$.
Uncertain unlabeled examples are excluded from prototype
updating.

\textbf{Prototypical alignment for supervised anchors.}
Let $\mathcal{B}_{S}=\mathcal{B}_{L}\cup\mathcal{B}_{m}$
denote the supervised anchor batch consisting of labeled
positive examples and the examples in the negative bank $\mathcal{D}_m$. Given a normalized representation $\bm{h}_i$, its similarity
to the prototype of class $c$ is defined as
\begin{equation}
s_{i,c}
=
\frac{\bm{h}_i^{\top}\bm{\mu}_{c}}{T},
\label{eq:prototype_similarity}
\end{equation}
where $T$ is a temperature parameter. We align each supervised
anchor with its corresponding prototype using
\begin{equation}
\mathcal{L}_{\mathrm{PA}}
=
-\frac{1}{|\mathcal{B}_{S}|}
\sum_{(\bm{x}_i,y_i)\in\mathcal{B}_{S}}
\log
\frac{
\exp(s_{i,y_i})
}{
\sum_{c=1}^{k}\exp(s_{i,c})
}.
\label{eq:l_pa}
\end{equation}
This objective pulls labeled positive examples and reliable
examples in the negative bank toward their corresponding prototypes while
simultaneously separating them from the other class
prototypes.

\textbf{Selective alignment for unlabeled examples.}
Directly aligning every unlabeled example according to its
pseudo-label may propagate prediction errors into the
representation space. We therefore apply prototype attraction
only to the confident examples selected by $m_i$. The
selective alignment loss is defined as
\begin{equation}
\mathcal{L}_{\mathrm{SA}}
=
\frac{1}{b_u}
\sum_{i=1}^{b_u}
\left[
\log\sum_{c=1}^{k}\exp(s_{i,c})
-
m_i s_{i,\widehat{y}_i}
\right].
\label{eq:l_sa}
\end{equation}

For a confident example with $m_i=1$, its individual loss
reduces to
\begin{equation}
-\log
\frac{
\exp(s_{i,\widehat{y}_i})
}{
\sum_{c=1}^{k}\exp(s_{i,c})
},
\label{eq:confident_alignment_loss}
\end{equation}
which attracts the example toward its predicted class
prototype while separating it from the remaining prototypes.
In contrast, an uncertain example with $m_i=0$ receives no
prototype attraction and is optimized only by the
log-sum-exp term, which discourages the uncertain example from
prematurely approaching any particular class prototype. This
selective non-alignment prevents unreliable pseudo-labels from
forming erroneous semantic clusters and thereby mitigates
confirmation bias in the representation space.

The overall selective prototypical alignment objective is
given by
\begin{equation}
\mathcal{L}_{\mathrm{SPA}}
=
\mathcal{L}_{\mathrm{PA}}
+
\mathcal{L}_{\mathrm{SA}}.
\label{eq:l_SPA}
\end{equation}
\begin{algorithm}[t]
\caption{Training Procedure of SPA-Mix}
\label{alg:spamix}
\begin{algorithmic}[1]
\Require Labeled positive set $X_{\text{L}}$, unlabeled set
$X_{\text{U}}$, bank capacity $m$, mining size $K_m$
\Ensure Trained feature encoder $\mathcal{F}$ and classifier $\mathcal{C}$

\State Initialize network parameters $\Theta$
\State Initialize negative bank
$\mathcal{D}_m^{0}\gets\varnothing$
\State Initialize marginal distribution
$\widehat{\bm q}_{0}\gets\frac{1}{k}\bm 1$
\State Initialize class prototypes
$\{\bm\mu_{c,0}\}_{c=1}^{k}$

\For{$t=1,\ldots,T_{\mathrm{iter}}$}
    \State Sample $\mathcal{B}_L\subset X_{\text{L}}$ and
    $\mathcal{B}_U\subset X_{\text{U}}$
    \State Construct weakly and strongly augmented views
    \State Compute logits and normalized representations using
    \eqref{eq:augmented_logits} and
    \eqref{eq:normalized_representation}
    \State Compute $\mathcal{L}_{\mathrm{sup}}^{P}$ using
    \eqref{eq:sup_p}

    \State Update $\widehat{\bm q}_t$ using the raw
    weak-view predictions via \eqref{eq:marginal_ema}
    \State Generate debiased pseudo-labels
    $\widehat y_i$ and selection indicators $m_i$ using
    \eqref{eq:debiased_prediction}--\eqref{eq:selection_indicator}
    \State Select the $K_m$ unlabeled examples with the
    lowest positive scores in \eqref{eq:positive_score} as
    $\mathcal{N}_t$
    \If{$|\mathcal{D}_m^{t-1}|\geq b$}
        \State Sample a negative batch
        $\mathcal{B}_m\subset\mathcal{D}_m^{t-1}$
        \State Compute $\mathcal{L}_{\mathrm{sup}}^{N}$ using
        \eqref{eq:sup_n}

        \State Pair $\mathcal{B}_m$ with $\mathcal{B}_L$
        and construct negative-mixup examples using
        \eqref{eq:negative_mixup_samples}
        \State Compute $\mathcal{L}_{\mathrm{mix}}^{N}$ using
        \eqref{eq:l_mix}

        \State Compute $\mathcal{L}_{\mathrm{DU}}$ using
        \eqref{eq:l_du}
        \State Update the class prototypes using
        $\mathcal{B}_L$, $\mathcal{B}_m$, and selected
        unlabeled examples via
        \eqref{eq:prototype update}
        \State Compute $\mathcal{L}_{\mathrm{SPA}}$ using
        \eqref{eq:l_SPA}
    \Else
        \State Set $\mathcal{L}_{\mathrm{sup}}^{N}$,
        $\mathcal{L}_{\mathrm{mix}}^{N}$,
        $\mathcal{L}_{\mathrm{DU}}$, and
        $\mathcal{L}_{\mathrm{SPA}}$ to zero
    \EndIf

    \State Compute $\mathcal{L}_{\mathrm{overall}}$ using
    \eqref{eq:l_overall}
    \State Update $\Theta$ by gradient descent
    \State $\mathcal{D}_m^{t}\gets
    \operatorname{FIFO}
    (\mathcal{D}_m^{t-1},\mathcal{N}_t;m)$
\EndFor

\State \Return $\mathcal{F}$ and $\mathcal{C}$
\end{algorithmic}
\end{algorithm}

\subsection{Overall Objective and Training Procedure}

The proposed components are integrated into a unified online
training procedure and optimized jointly. At each iteration,
the raw weak-view predictions of unlabeled examples are used
to update the marginal prediction distribution and mine
negative candidates. The former provides debiased
pseudo-labels for unsupervised learning, while the latter are
progressively inserted into the dynamic negative bank. Once the negative bank contains sufficient examples to
form a mini-batch, the selected negative examples provide
direct negative supervision and are further interpolated
with labeled positive examples through negative mixup
to extend negative supervision toward the decision
boundary. Meanwhile, the
supervised anchors and selected pseudo-labeled examples are
used to update the class prototypes and optimize the selective
prototypical alignment objective. All objectives are jointly optimized as
\begin{equation}
\begin{split}
\mathcal{L}_{\mathrm{overall}}
={}&
\mathcal{L}_{\mathrm{sup}}^{P}
+
\mathcal{L}_{\mathrm{sup}}^{N}
+
\mathcal{L}_{\mathrm{mix}}^{N}
\\
&+
\mathcal{L}_{\mathrm{DU}}
+
\mathcal{L}_{\mathrm{SPA}}.
\end{split}
\label{eq:l_overall}
\end{equation}

During the initial iterations in which the negative bank does not contain
enough examples to form a mini-batch, the objectives involving
the negative bank are temporarily set to zero. After the bank becomes ready, all objectives are
jointly activated. The complete training procedure is summarized in
Algorithm~\ref{alg:spamix}.


\begin{table*}[!t]
\centering
\caption{
Comparison with state-of-the-art methods on five benchmark
datasets. Results are reported as mean$\pm$standard deviation
(\%) over three independent runs. The best and second-best
results among methods trained without labeled negative
examples are highlighted in \textbf{bold} and
\underline{underlined}, respectively. $^{*}$ indicates MPU
methods that require the ground-truth class prior during training. Higher
values indicate better performance.
}
\label{tab:main_results}

\scriptsize
\setlength{\tabcolsep}{2.0pt}
\renewcommand{\arraystretch}{1.12}

\begin{adjustbox}{max width=\textwidth}
\begin{tabular}{@{}lcccccccccc@{}}
\toprule
\multirow{2}{*}{Method}
& \multicolumn{2}{c}{F-MNIST}
& \multicolumn{2}{c}{CIFAR-10}
& \multicolumn{2}{c}{CIFAR-100}
& \multicolumn{2}{c}{SVHN}
& \multicolumn{2}{c}{Tiny-IN} \\
\cmidrule(lr){2-3}
\cmidrule(lr){4-5}
\cmidrule(lr){6-7}
\cmidrule(lr){8-9}
\cmidrule(lr){10-11}
& Acc. & M-F1
& Acc. & M-F1
& Acc. & M-F1
& Acc. & M-F1
& Acc. & M-F1 \\
\midrule

\multicolumn{11}{l}{\textit{Naive baseline}} \\
U-as-N
& $62.38{\pm}3.12$ & $66.90{\pm}4.17$
& $62.47{\pm}6.22$ & $66.33{\pm}5.43$
& $34.54{\pm}5.83$ & $40.29{\pm}4.90$
& $72.50{\pm}3.15$ & $77.36{\pm}3.99$
& $23.47{\pm}2.94$ & $30.41{\pm}3.23$ \\

\midrule
\multicolumn{11}{l}{\textit{MPU methods}$^{*}$} \\

mPU~\cite{DBLP:conf/ijcai/XuX0T17}
& $83.41{\pm}2.37$ & $83.36{\pm}2.44$
& $82.68{\pm}2.08$ & $82.52{\pm}2.16$
& $48.91{\pm}1.85$ & $49.34{\pm}1.91$
& $90.84{\pm}1.62$ & $90.31{\pm}1.75$
& $29.73{\pm}2.26$ & $28.51{\pm}2.31$ \\

AREA~\cite{DBLP:conf/icdm/ShuLY020}
& $86.32{\pm}3.15$ & $86.37{\pm}3.15$
& $84.76{\pm}1.21$ & $84.70{\pm}1.33$
& $53.74{\pm}2.10$ & $54.70{\pm}1.98$
& $92.95{\pm}1.34$ & $92.44{\pm}1.41$
& $32.65{\pm}2.53$ & $32.57{\pm}2.72$ \\

ESA~\cite{DBLP:conf/wsdm/Li0YX25}
& \underline{$88.47{\pm}1.76$} & $88.40{\pm}1.83$
& $84.24{\pm}2.91$ & $84.32{\pm}3.04$
& $57.86{\pm}1.69$ & \underline{$58.28{\pm}1.77$}
& $93.38{\pm}0.91$ & \underline{$93.86{\pm}1.02$}
& $34.72{\pm}2.14$ & $34.45{\pm}2.23$ \\

\midrule
\multicolumn{11}{l}{\textit{Open-set semi-supervised methods}} \\

IOMatch~\cite{DBLP:conf/iccv/00100S023}
& $80.44{\pm}2.09$ & $78.75{\pm}2.16$
& $78.76{\pm}2.34$ & $76.24{\pm}2.45$
& $47.39{\pm}3.03$ & $48.01{\pm}2.91$
& $88.12{\pm}1.99$ & $85.04{\pm}2.02$
& $31.57{\pm}2.41$ & $35.88{\pm}2.57$ \\

SCOMatch~\cite{DBLP:conf/eccv/WangXHMXY24}
& $87.16{\pm}1.44$ & $87.20{\pm}1.55$
& $84.28{\pm}1.99$ & $84.20{\pm}2.14$
& $55.71{\pm}2.47$ & $54.78{\pm}2.32$
& $92.39{\pm}1.95$ & $92.01{\pm}2.57$
& $35.40{\pm}1.30$ & $35.26{\pm}1.39$ \\

ProSub~\cite{DBLP:conf/eccv/WallinSKH24}
& $86.02{\pm}1.51$ & $85.88{\pm}1.62$
& $83.11{\pm}1.87$ & $82.96{\pm}2.05$
& $54.03{\pm}2.38$ & $53.14{\pm}2.29$
& $91.18{\pm}1.76$ & $90.84{\pm}2.13$
& $36.67{\pm}1.42$ & $36.48{\pm}1.54$ \\

PAF~\cite{han2026paf}
& $88.43{\pm}1.21$ & \underline{$88.51{\pm}1.30$}
& \underline{$85.67{\pm}1.54$} & \underline{$85.58{\pm}1.68$}
& \underline{$58.26{\pm}2.01$} & $57.49{\pm}1.94$
& \underline{$93.51{\pm}1.32$} & $93.08{\pm}1.61$
& \underline{$37.82{\pm}1.08$} & \underline{$37.55{\pm}1.17$} \\

\midrule
\textbf{Ours}
& \bm{$91.46{\pm}1.20$} & \bm{$91.39{\pm}1.12$}
& \bm{$91.96{\pm}0.97$} & \bm{$91.99{\pm}0.99$}
& \bm{$64.43{\pm}0.93$} & \bm{$64.41{\pm}0.94$}
& \bm{$96.02{\pm}1.01$} & \bm{$96.01{\pm}0.96$}
& \bm{$48.98{\pm}1.45$} & \bm{$48.79{\pm}1.34$} \\

\midrule
\multicolumn{11}{l}{\textit{Fully supervised baseline}} \\

Full supervision
& $91.72{\pm}0.97$ & $91.66{\pm}1.11$
& $92.29{\pm}1.25$ & $92.30{\pm}1.14$
& $70.04{\pm}1.72$ & $70.02{\pm}2.03$
& $96.24{\pm}1.36$ & $96.01{\pm}1.28$
& $57.13{\pm}2.09$ & $56.95{\pm}1.95$ \\

\bottomrule
\end{tabular}
\end{adjustbox}

\end{table*}

\section{Experiments}
To demonstrate the effectiveness of our proposed SPA-Mix,
in this section, we perform exhaustive experiments on several
publicly available benchmark datasets and real-world datasets.

\subsection{Experimental Settings}
\label{sec:experimental_settings}

\textbf{Datasets and MPU Protocol.}
We evaluate the proposed method on five widely used image
classification benchmarks, including Fashion-MNIST~\cite{DBLP:journals/corr/abs-1708-07747},
CIFAR-10~\cite{krizhevsky2009learning}, CIFAR-100~\cite{krizhevsky2009learning}, SVHN~\cite{netzer2011reading}, and Tiny-ImageNet~\cite{le2015tiny}. For each
dataset, the original semantic categories are partitioned into
a set of positive classes $\mathcal{C}_{P}$ and one negative
class $\mathcal{C}_{N}$.

For Fashion-MNIST, CIFAR-10, and SVHN, we treat classes
``$0$''--``$8$'' as positive classes and class ``$9$'' as the negative
class, i.e.,
$\mathcal{C}_{P}=\{0,\ldots,8\}$ and
$\mathcal{C}_{N}=\{9\}$. For CIFAR-100, the first 99 classes
are regarded as positive classes, while class ``$99$'' is used as the negative class. Accordingly, we set
$\mathcal{C}_{P}=\{0,\ldots,98\}$ and
$\mathcal{C}_{N}=\{99\}$. For Tiny-ImageNet, the first 199
classes are treated as positive classes and the remaining class
is treated as the negative class, i.e.,
$\mathcal{C}_{P}=\{0,\ldots,198\}$ and
$\mathcal{C}_{N}=\{199\}$.

Following mPU~\cite{DBLP:conf/ijcai/XuX0T17}, we randomly select $50\%$ of the training examples
from each positive class to construct the labeled positive set
$X_{L}$. The remaining positive examples and all
examples from the negative class are combined to form the
unlabeled set $X_{U}$. The labels of all examples
in $X_{U}$ are concealed throughout training.
Consequently, the learning algorithm has access to labeled
examples from multiple positive classes but no labeled negative
example. We use the official test sets of Fashion-MNIST,
CIFAR-10, CIFAR-100, and SVHN for evaluation. For
Tiny-ImageNet, the official validation set is used as the test
set.

\textbf{Compared Methods.}
We compare our method with two groups of closely related
approaches. The first group consists of representative
multi-positive and unlabeled learning methods, including
mPU~\cite{DBLP:conf/ijcai/XuX0T17}, AREA~\cite{DBLP:conf/icdm/ShuLY020}, and ESA~\cite{DBLP:conf/wsdm/Li0YX25}.
The second group includes representative open-set
semi-supervised learning (OSSL) methods~\cite{sun2026reconstruction, sun2025class, li2025towards, yang2024robust, wallin2024improving, ma2023rethinking}, including
IOMatch~\cite{DBLP:conf/iccv/00100S023}, SCOMatch~\cite{DBLP:conf/eccv/WangXHMXY24},
ProSub~\cite{DBLP:conf/eccv/WallinSKH24}, and PAF~\cite{han2026paf}.

These OSSL methods are closely related to
our problem because the labeled positive classes can be
regarded as in-distribution classes, whereas the negative class
appears only in the unlabeled data and can be regarded as an
unknown class. For IOMatch and SCOMatch, which explicitly
model out-of-distribution examples as an additional category,
the predicted unknown category is directly mapped to the
negative class in our MPU protocol. For ProSub and PAF,
the examples identified as out-of-distribution are assigned to the
negative class, while the remaining examples are classified
among the positive classes.

We additionally include an unlabeled-as-negative baseline,
denoted as U-as-N, which assigns the negative label to
every unlabeled training example and jointly trains the
classifier using the labeled positive and pseudo-negative
examples. A fully supervised model trained with the ground-truth labels of
all training examples is further reported as an approximate
performance upper bound.

For a fair comparison, all methods use the same
labeled-unlabeled partition, feature extractor, and evaluation
protocol. Method-specific hyperparameters are set according to
the corresponding original papers or official implementations.

\begin{table*}[!t]
\centering
\caption{
Ablation study of the proposed components on CIFAR-10 and
CIFAR-100. Results are reported as mean$\pm$standard deviation
of classification accuracy (\%) over three independent runs.
``DNB'', ``NM'', ``DUL'', and ``SPA'' denote the dynamic negative bank,
negative mixup, debiased unsupervised learning, and selective
prototypical alignment, respectively. Since NM relies on the
negative examples stored in DNB, it is also disabled when DNB
is removed.
}
\label{tab:ablation_components}

\small
\setlength{\tabcolsep}{10pt}
\renewcommand{\arraystretch}{1.15}

\begin{tabular}{lcccccc}
\toprule
\multirow{2}{*}{Variant}
& \multicolumn{4}{c}{Components}
& \multicolumn{2}{c}{Accuracy (\%)} \\
\cmidrule(lr){2-5}
\cmidrule(lr){6-7}
& DNB & NM & DUL & SPA
& CIFAR-10 & CIFAR-100 \\
\midrule

w/o DNB
& \xmark & \xmark & \cmark & \cmark
& $68.73\pm4.39$ & $41.40\pm4.27$ \\

w/o NM
& \cmark & \xmark & \cmark & \cmark
& $88.35\pm1.80$ & $60.19\pm1.57$ \\

w/o DUL
& \cmark & \cmark & \xmark & \cmark
& $84.13\pm2.34$ & $53.91\pm1.60$ \\

w/o SPA
& \cmark & \cmark & \cmark & \xmark
& $86.44\pm2.02$ & $57.89\pm2.46$ \\

\midrule

Full SPA-Mix
& \cmark & \cmark & \cmark & \cmark
& $\bm{91.96\pm0.97}$ & $\bm{64.43\pm0.93}$ \\

\bottomrule
\end{tabular}
\end{table*}

\textbf{Implementation Details.}
For Fashion-MNIST, we employ a LeNet-style~\cite{lecun1998gradient} convolutional
network as the feature extractor. For CIFAR-10, CIFAR-100,
SVHN, and Tiny-ImageNet, we use ResNet-18~\cite{DBLP:conf/cvpr/HeZRS16}. A two-layer
projection head maps the backbone features into a
128-dimensional $\ell_2$-normalized representation space for
prototypical learning.

All models are optimized using AdamW~\cite{DBLP:conf/iclr/LoshchilovH19} with an initial learning
rate of $3\times10^{-4}$, and a weight decay of $5\times10^{-4}$.
The learning rate is decayed to $10^{-6}$ using a cosine
annealing schedule. Training lasts for 200 epochs with 1,024
iterations per epoch. The labeled and unlabeled batch sizes are
set to 64 and 448, respectively. We maintain an exponential
moving average of the model parameters with a decay factor of
0.999 and use the averaged model for evaluation.

The capacity of the dynamic negative bank is set to $m=144$.
At each training iteration, we insert two high-confidence
negative examples into the bank for all datasets except
Tiny-ImageNet, where only one example is inserted.
Once the bank contains at least 64 examples, we sample
64 examples from it at each iteration to provide explicit
negative supervision. The negative mixup
parameter is set to $\alpha=0.4$. For debiased unsupervised
learning, the momentum coefficient of the marginal prediction
estimate and the debiasing strength are set to $\rho=0.999$
and $\gamma=0.8$, respectively. The confidence threshold is
set to $\tau=0.95$ for Fashion-MNIST, CIFAR-10, CIFAR-100,
and SVHN. Since Tiny-ImageNet contains substantially more
categories and generally produces lower maximum prediction
confidence, we use a lower threshold of $\tau=0.7$ to retain
a sufficient number of reliable pseudo-labels.

For selective prototypical alignment, the prototype momentum and
temperature are set to
$\beta=0.99$ and $T=0.1$, respectively. 

\textbf{Evaluation Protocol.}
We evaluate all methods using accuracy and
macro-averaged F1-score (Macro-F1). Accuracy measures the
overall proportion of correctly classified test examples,
whereas Macro-F1 independently computes the F1-score for each
class and then averages the results across all classes.
Compared with accuracy, Macro-F1 assigns equal importance to
each class and is therefore less affected by class-frequency
imbalance, particularly when the negative class is
underrepresented. Each experiment is
repeated using three independent random seeds, and the mean
and standard deviation of both metrics are reported.

\subsection{Comparison with State-of-the-art Methods}
Table~\ref{tab:main_results} compares our method with
representative MPU and OSSL
methods on five benchmark datasets. We report both
classification accuracy and Macro-F1 to evaluate the overall
and class-balanced classification performance. The following
observations can be made from the results.

\textbf{Overall Performance.}
Our method achieves the highest mean accuracy on all five
datasets among the methods trained without labeled negative
examples. Compared with the strongest competitor on each
dataset, our method achieves an average improvement of 5.82
percentage points. The improvement is particularly pronounced
on CIFAR-100 and Tiny-ImageNet, reaching 6.17 and 11.16
percentage points, respectively. These results
indicate that our method remains effective as the number of
positive classes increases and the negative class becomes
increasingly underrepresented in the unlabeled set.

\textbf{Comparison with MPU Methods.}
Although mPU, AREA, and ESA are provided with the
ground-truth class prior, our method
consistently achieves higher accuracy without requiring such
oracle information. Compared with the strongest MPU baseline,
our method improves accuracy by 6.57 percentage points on
CIFAR-100 and 14.26 percentage points on Tiny-ImageNet.
This advantage suggests that selectively constructing reliable
negative supervision is more effective than relying on the ground-truth class prior, particularly as the number of
positive classes increases.

\textbf{Comparison with OSSL Methods.}
Our method also consistently outperforms IOMatch, SCOMatch,
ProSub, and PAF after adapting their unknown predictions to
the negative class in our MPU evaluation protocol. Compared
with the strongest OSSL competitor, our method improves
accuracy by 6.17 percentage points on CIFAR-100 and 11.16
percentage points on Tiny-ImageNet. Existing OSSL methods
primarily focus on distinguishing or filtering unknown examples,
whereas our method further converts reliable negative
candidates into explicit negative supervision through the
dynamic negative bank and negative mixup. This design is
better suited to the MPU objective, in which the negative
class needs to be explicitly learned rather than merely
rejected as unknown.

\textbf{Comparison with Full Supervision.}
Despite having no access to labeled negative examples, our
method performs comparably to the fully supervised baseline
on Fashion-MNIST, CIFAR-10, and SVHN, with accuracy gaps of
only 0.26, 0.33, and 0.22 percentage points, respectively.
Even on the more challenging CIFAR-100 and Tiny-ImageNet
datasets, the accuracy gaps remain limited to 5.61 and 8.15
percentage points, respectively, further demonstrating the
effectiveness of our method in MPU settings with large class
spaces.

Overall, the comparison demonstrates that the proposed method
can effectively learn the negative class and exploit unlabeled
examples without access to either labeled negatives
or the ground-truth class prior. The contributions of its
individual components are further investigated in the
following ablation studies.

\begin{figure*}[!t]
    \centering
    \subfloat[CIFAR-10]{
        \includegraphics[width=0.44\textwidth]
        {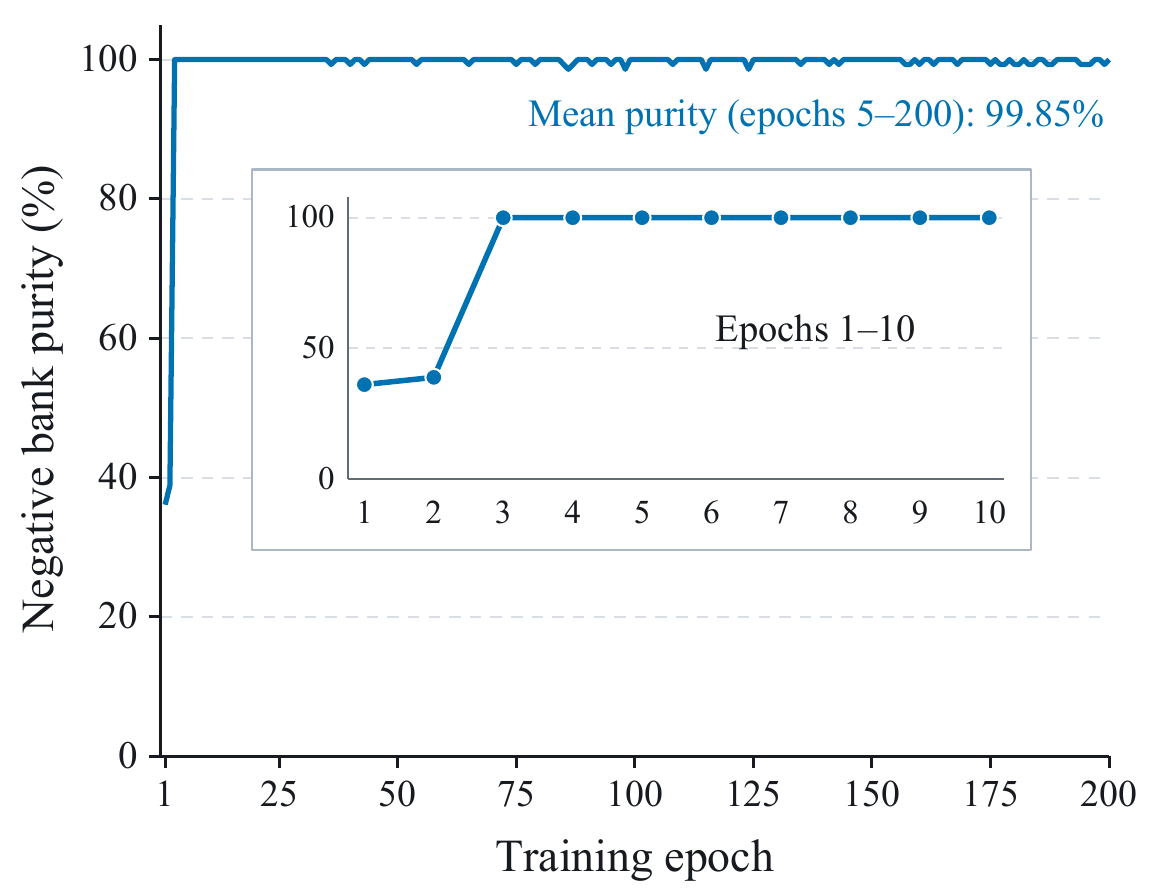}
    }
    \hspace{0.04\textwidth}
    \subfloat[CIFAR-100]{
        \includegraphics[width=0.44\textwidth]
        {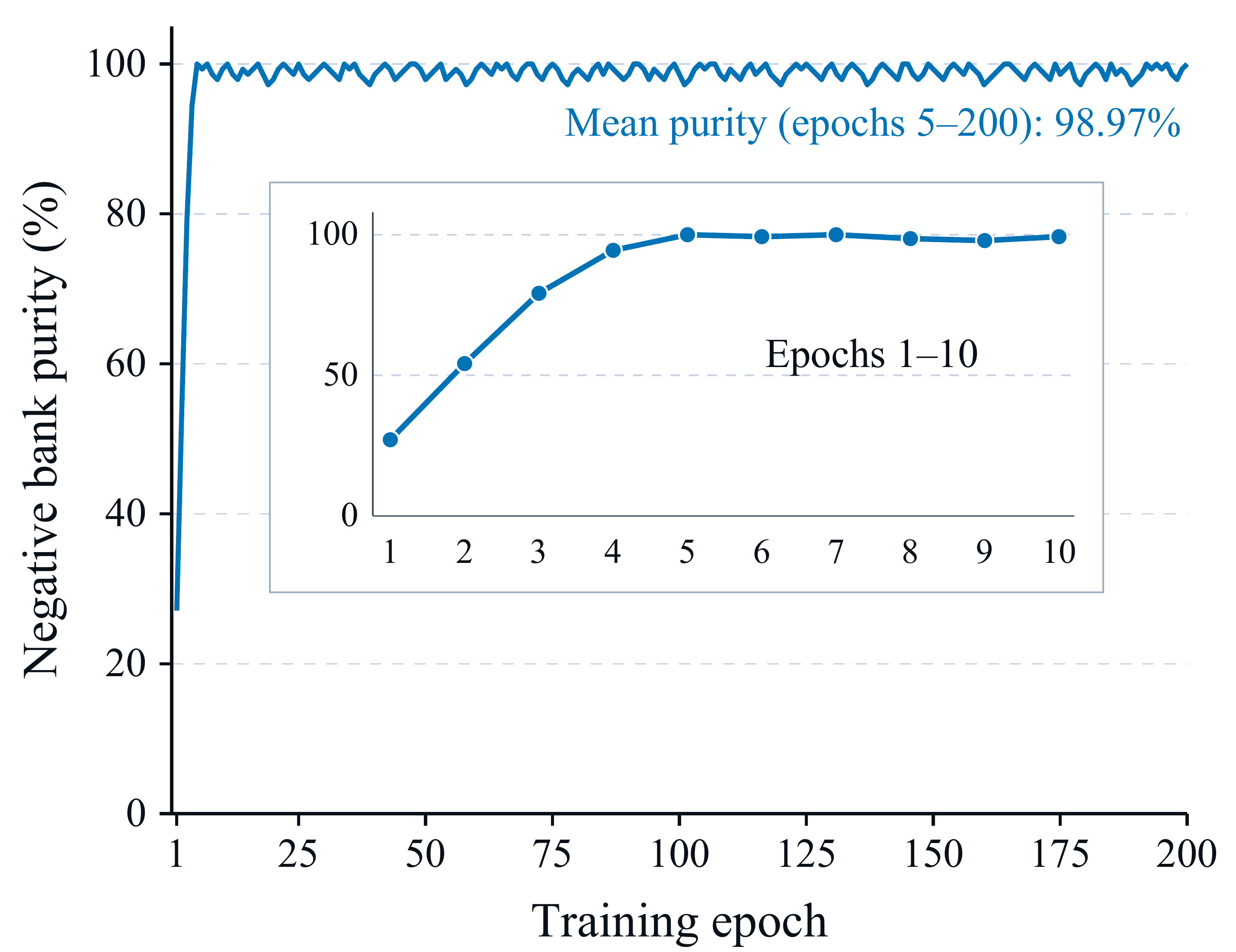}
    }
    \caption{
    Evolution of negative bank purity during training on
    CIFAR-10 and CIFAR-100. Negative bank purity measures
    the proportion of stored examples that belong to the
    ground-truth negative class. The insets illustrate
    the evolution of purity during the first ten epochs.
    The annotated values indicate the average purity
    over epochs 5--200.
    }
    \label{fig:bank_purity}
\end{figure*}

\subsection{Ablation Studies}

To investigate the contribution of each component, we conduct
ablation experiments on CIFAR-10 and CIFAR-100. These two
datasets represent classification problems with relatively
small and large class spaces, respectively. We evaluate four
variants by removing the dynamic negative bank (DNB), negative
mixup (NM), debiased unsupervised learning (DUL), or selective
prototypical alignment (SPA) from the complete SPA-Mix
framework. Since negative mixup draws its negative anchors
from the dynamic negative bank, NM is also disabled in the
variant without DNB. All the remaining training settings are
kept unchanged for a fair comparison. The results are reported
in Table~\ref{tab:ablation_components}.

\textbf{Effect of Dynamic Negative Bank.}
Removing the dynamic negative bank decreases accuracy by
23.23 and 23.03 percentage points on CIFAR-10 and CIFAR-100,
respectively, representing the largest degradation among all
the ablation variants. Without the dynamic negative bank, the
model cannot identify and retain reliable negative examples
from unlabeled data, resulting in insufficient supervision for
learning the negative class.

\textbf{Effect of Negative Mixup.}
Removing negative mixup decreases accuracy by 3.61 and 4.24
percentage points on CIFAR-10 and CIFAR-100, respectively.
Without negative mixup, the model relies primarily on the easy
negative examples mined by the dynamic negative bank. It
therefore receives insufficient negative supervision near the
decision boundary. By interpolating the selected
negative examples with labeled positive examples, negative
mixup extends negative supervision toward the decision
boundary, thereby helping to mitigate the boundary bias
induced by training only on easy negatives.

\textbf{Effect of Debiased Unsupervised Learning.}
Removing debiased unsupervised learning decreases accuracy by
7.83 and 10.52 percentage points on CIFAR-10 and CIFAR-100,
respectively. Without debiased unsupervised learning, the model
mainly relies on labeled positives and negatives
sampled from the dynamic negative bank. Consequently, the
remaining unlabeled examples cannot be fully exploited to
provide additional classification supervision.

\textbf{Effect of Selective Prototypical Alignment.}
Removing selective prototypical alignment decreases accuracy
by 5.52 and 6.54 percentage points on CIFAR-10 and CIFAR-100,
respectively. Without selective prototypical alignment, reliable
examples are not explicitly pulled toward their corresponding
class prototypes, while uncertain examples are not pushed away
from all prototypes. Consequently, the learned representations
exhibit reduced intra-class compactness and inter-class
discriminability. The larger degradation on CIFAR-100
indicates that learning a well-structured representation space
is particularly important as the number of positive classes
increases.

\begin{figure}[!t]
    \centering
    \includegraphics[width=\columnwidth]{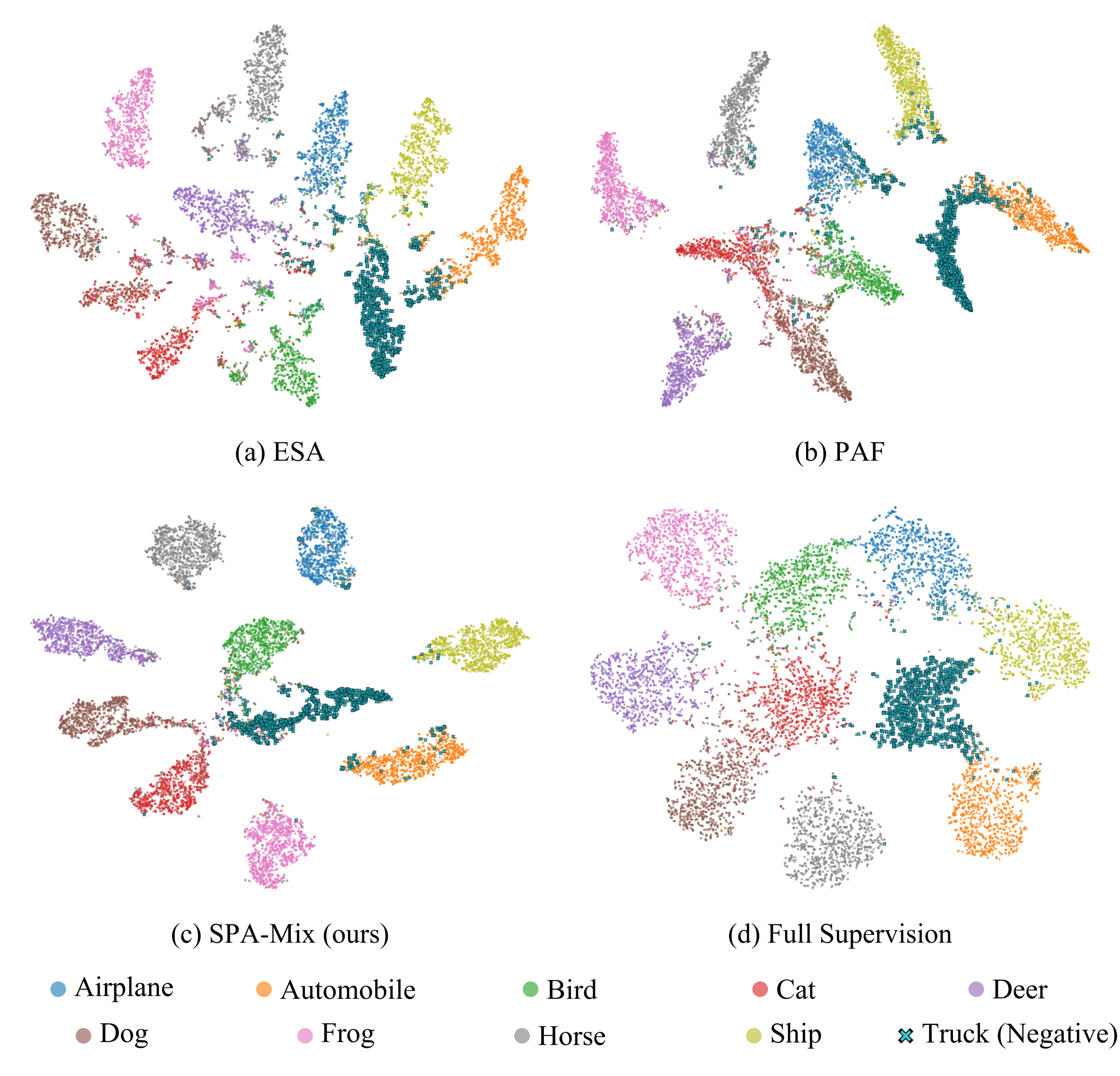}
    \caption{
    t-SNE visualization of the representations learned by ESA,
    PAF, SPA-Mix, and the fully supervised model on CIFAR-10.
    Different colors denote different ground-truth classes, and
    the truck class is treated as the negative class. The fully
    supervised model is included as a reference.
    }
    \label{fig:embedding_visualization}
\end{figure}

\begin{figure*}[!t]
\centering
\includegraphics[width=\textwidth]
{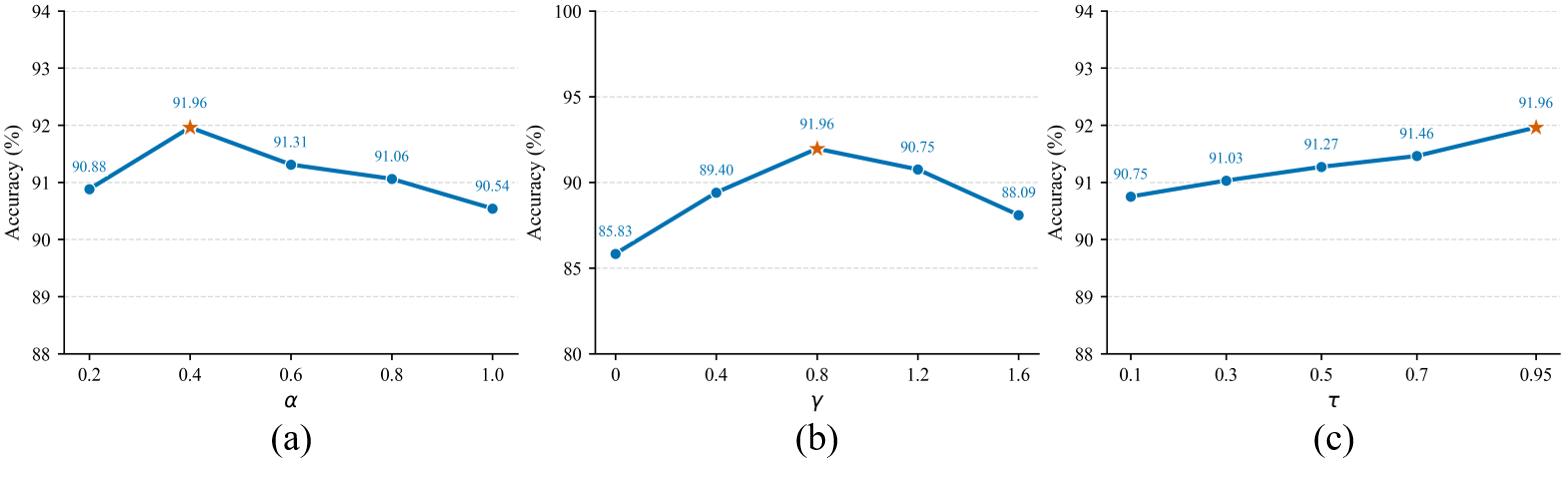}
\caption{
Sensitivity of SPA-Mix to its key hyperparameters on
CIFAR-10. (a), (b), and (c) show the impact of different
values of $\alpha$, $\gamma$, and $\tau$ on test
accuracy, respectively. The orange stars indicate the default
settings.
}
\label{fig:hyperparameter_sensitivity}
\end{figure*}

\subsection{Reliability of the Dynamic Negative Bank}
\label{sec:bank_purity}
To investigate whether the examples selected for the negative bank are reliable, we examine the evolution of negative bank purity throughout training on CIFAR-10 and CIFAR-100. Specifically, we define negative bank purity as the proportion
of examples in the dynamic negative bank that belong to the
ground-truth negative class. Let $\mathcal{D}_{m}^{(e)}$
denote the negative bank at the end of epoch $e$. The
corresponding purity is defined as
\begin{equation}
    \mathrm{Purity}(e)=
    \frac{1}{|\mathcal{D}_{m}^{(e)}|}
    \sum_{i=1}^{|\mathcal{D}_{m}^{(e)}|}
    \mathbb{I}(y_{i,e}=k),
    \label{eq:bank_purity}
\end{equation}
where $y_{i,e}$ denotes the ground-truth label of
the $i$-th example stored in the bank, and $\mathbb{I}(\cdot)$
is the indicator function.

As shown in Figure~\ref{fig:bank_purity}, the negative bank
initially exhibits relatively low purity on both datasets,
as the classifier has limited ability to distinguish negative
examples from positive ones early in training. However,
the purity increases rapidly, reaching $100\%$ at the third
and fifth epochs on CIFAR-10 and CIFAR-100, respectively.
Despite minor fluctuations, the negative bank maintains
a high level of purity throughout the subsequent training
process, achieving an average purity of $99.85\%$ on
CIFAR-10 and $98.97\%$ on CIFAR-100 over epochs 5--200. These observations provide empirical
evidence that the dynamic negative bank can effectively
identify reliable negative examples from unlabeled data,
thereby providing reliable negative supervision for
classifier training.

\subsection{Embedding Visualization}

To qualitatively evaluate the discriminability of the learned
representations, we visualize the feature embeddings produced
by ESA, PAF, SPA-Mix, and the fully supervised model on
CIFAR-10 using t-SNE~\cite{van2008visualizing}. As shown in Figure~\ref{fig:embedding_visualization}, the
representations learned by ESA are relatively fragmented, with
considerable overlap among different classes in the central
region. The negative examples are also distributed across
multiple regions and frequently mixed with positive examples.
Although PAF produces more coherent class-wise
structures, noticeable local overlap remains between several
classes. In particular, its negative examples are still mixed
with some positive classes. These observations suggest that
existing methods struggle to learn representations that
simultaneously exhibit high intra-class compactness and strong
inter-class separability in the absence of labeled negative
examples.

In comparison, our SPA-Mix produces substantially more compact
class-wise clusters with clearer boundaries between different
classes. The negative examples are concentrated in a more
coherent region and are more effectively separated from the
positive classes. These observations demonstrate that
SPA-Mix can learn highly discriminative representations with
enhanced intra-class compactness and inter-class separability,
despite having no access to labeled negative examples during
training.

\subsection{Robustness and Sensitivity Analyses}

The main experiments are conducted using a fixed labeled
ratio, negative-class choice, and hyperparameter configuration.
To examine whether the performance of SPA-Mix depends on these
specific settings, we conduct additional robustness and
sensitivity analyses on CIFAR-10 and CIFAR-100. First, we vary
the proportion of labeled positive examples to evaluate the
robustness of SPA-Mix under different annotation budgets.
Second, we designate different semantic classes as the negative
class to investigate its robustness to the negative-class
choice. Finally, we analyze the sensitivity of SPA-Mix to its
key hyperparameters. Unless otherwise specified, all remaining
training configurations are kept identical to those used in
the main experiments, and the average accuracy over three
independent runs is reported.

\begin{figure}[!t]
\centering
\subfloat[CIFAR-10\label{fig:labeled_ratio_cifar10}]{
    \includegraphics[width=0.47\columnwidth]
    {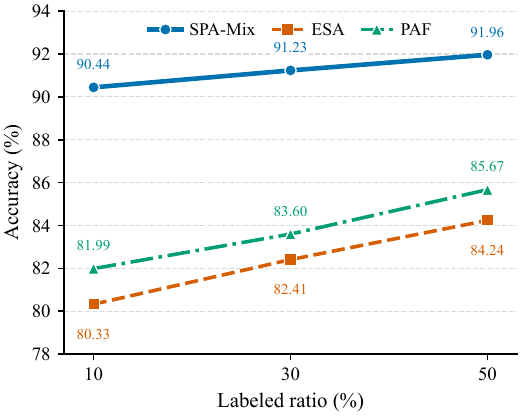}
}
\hfill
\subfloat[CIFAR-100\label{fig:labeled_ratio_cifar100}]{
    \includegraphics[width=0.47\columnwidth]
    {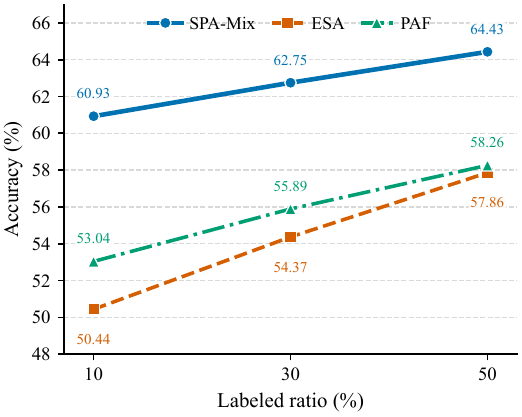}
}
\caption{
Sensitivity to the labeled ratio on CIFAR-10 and CIFAR-100.
}
\label{fig:labeled_ratio}
\end{figure}

\textbf{Sensitivity to the Labeled Ratio.}
To evaluate the sensitivity of SPA-Mix to the labeled ratio, we vary the proportion of labeled examples within each
positive class from 10\% to 50\%. As shown in Figure~\ref{fig:labeled_ratio}, the
accuracy of all methods increases as more labeled positive
examples become available. Nevertheless, SPA-Mix consistently
achieves the highest accuracy under all labeled ratios on both
datasets.

More importantly, SPA-Mix exhibits substantially smaller
performance degradation when the labeled ratio decreases from
50\% to 10\%. Specifically, its accuracy decreases by only
1.52 percentage points on CIFAR-10 and 3.50 percentage points
on CIFAR-100. In comparison, the corresponding decreases are
3.91 and 7.42 percentage points for ESA, and 3.68 and 5.22
percentage points for PAF. Under the most limited 10\% setting,
SPA-Mix outperforms the strongest baseline by 8.45 percentage
points on CIFAR-10 and 7.89 percentage points on CIFAR-100.
These results demonstrate that SPA-Mix is less dependent on
the availability of labeled positive examples and remains
effective under limited annotation budgets.

\textbf{Sensitivity to Negative-Class Choice.}
To evaluate whether the performance of SPA-Mix depends on a
particular negative class, we select three representative
classes from each dataset. Specifically, classes 0, 5, and 9
are treated as the negative class on CIFAR-10,
while classes 0, 50, and 99 are considered on CIFAR-100. As shown in Table~\ref{tab:negative_class_choice}, SPA-Mix
consistently achieves the highest accuracy under all the
considered negative-class choices. On CIFAR-10, its accuracy
ranges from 91.52\% to 91.96\%, resulting in a variation of
only 0.44 percentage points. On CIFAR-100, SPA-Mix achieves accuracies between 64.10\% and
65.19\%, with a limited variation of 1.09 percentage points. SPA-Mix also exhibits
lower standard deviations than ESA and PAF under all the
examined settings. These results suggest that the effectiveness
of SPA-Mix is robust across the negative-class choices and that it can construct reliable
negative supervision across different semantic categories.

\begin{table}[!t]
\centering
\caption{
Sensitivity to the negative-class choice on CIFAR-10 and
CIFAR-100. Results are reported as mean$\pm$standard deviation
of accuracy (\%) over three independent runs. The best results are highlighted in \textbf{bold}. Higher values
indicate better performance.
}
\label{tab:negative_class_choice}

\scriptsize
\setlength{\tabcolsep}{3.0pt}
\renewcommand{\arraystretch}{1.12}

\begin{tabular}{@{}lcccc@{}}
\toprule
Dataset & Negative class & ESA & PAF & SPA-Mix \\
\midrule

\multirow{3}{*}{CIFAR-10}
& 0
& $83.57{\pm}3.39$ & $85.34{\pm}1.46$ & \bm{$91.52{\pm}0.99$} \\

& 5
& $84.57{\pm}3.21$ & $85.03{\pm}1.89$ & \bm{$91.83{\pm}1.01$} \\

& 9
& $84.24{\pm}2.91$ & $85.67{\pm}1.54$ & \bm{$91.96{\pm}0.97$} \\

\midrule

\multirow{3}{*}{CIFAR-100}
& 0
& $56.05{\pm}1.59$ & $57.87{\pm}1.93$ & \bm{$64.10{\pm}0.89$} \\

& 50
& $55.95{\pm}1.83$ & $59.09{\pm}1.94$ & \bm{$65.19{\pm}1.10$} \\

& 99
& $57.86{\pm}1.69$ & $58.26{\pm}2.01$ & \bm{$64.43{\pm}0.93$} \\

\bottomrule
\end{tabular}
\end{table}

\textbf{Sensitivity to Key Hyperparameters.}
To examine whether the performance of SPA-Mix depends on
finely tuned hyperparameters, we investigate its sensitivity
to three key parameters: the mixing parameter $\alpha$, the
debiasing strength $\gamma$, and the pseudo-label confidence
threshold $\tau$. We vary one parameter at a time while fixing all the remaining parameters at their default values. We vary $\alpha$ from
0.2 to 1.0, $\gamma$ from 0 to 1.6, and $\tau$ from 0.1 to
0.95. The corresponding
classification accuracy is reported in
Figure~\ref{fig:hyperparameter_sensitivity}.

From the curves in Figure~\ref{fig:hyperparameter_sensitivity},
we observe that SPA-Mix is relatively stable when $\alpha$ and $\tau$ vary over a wide range. In particular,
the accuracy ranges from 90.75\% to 91.96\% as $\tau$
increases from 0.1 to 0.95, suggesting that SPA-Mix maintains
competitive performance across different pseudo-label
confidence thresholds. In contrast, $\gamma$ has a
more pronounced influence on performance. Setting
$\gamma=0$ reduces the accuracy to 85.83\%, whereas the best
accuracy of 91.96\% is obtained at $\gamma=0.8$. This result
confirms the importance of debiasing, while an excessively
large $\gamma$ may overcorrect the prediction bias. Moreover,
$\alpha=0.4$ yields the highest accuracy,
suggesting that an appropriate mixing strength is
beneficial for negative mixup.

\subsection{Design Analysis of Negative Mixup}
\label{sec:negative_mixup_design}
To examine the effectiveness of the proposed negative mixup
design, we compare it with both a variant without mixup and
a conventional Mixup~\cite{DBLP:journals/corr/abs-1710-09412} baseline on CIFAR-10 and CIFAR-100.
This experiment investigates whether the proposed design
provides additional benefits beyond standard interpolation
regularization.

As shown in Table~\ref{tab:negative_mixup_design}, our
method improves accuracy over the variant without negative
mixup by 3.61 and 4.24 percentage points on CIFAR-10 and
CIFAR-100, respectively. Compared with conventional Mixup,
our method achieves further improvements of 2.03 and
3.08 percentage points on the two datasets. The improvements over conventional Mixup support the
effectiveness of our negative mixup design. Specifically, our method facilitates the extension
of negative supervision toward the decision boundary,
thereby helping to mitigate the boundary bias induced by
training only on easy negatives.
\begin{table}[t]
\centering
\caption{Design analysis of negative mixup.
Results are reported as mean $\pm$ standard deviation
of accuracy (\%) over three independent runs.
The best results are highlighted in bold.}
\label{tab:negative_mixup_design}
\begin{tabular}{lcc}
\hline
Variant & CIFAR-10 & CIFAR-100 \\
\hline
w/o Negative Mixup    & $88.35{\pm}1.80$ & $60.19{\pm}1.57$ \\
Conventional Mixup    & $89.93{\pm}1.44$ & $61.35{\pm}1.30$ \\
Negative Mixup (Ours) & $\bm{91.96{\pm}0.97}$ & $\bm{64.43{\pm}0.93}$\\
\hline
\end{tabular}
\end{table}

\section{Conclusion}

In this paper, we propose a new MPU learning algorithm
termed SPA-Mix, which progressively discovers reliable
negative supervision from unlabeled data and learns
discriminative representations without requiring the
ground-truth class prior. SPA-Mix offers three main
advantages: 1) The dynamic negative bank provides explicit negative supervision, and negative mixup extends this supervision toward the decision boundary, thereby helping to mitigate the boundary bias induced by training only on easy negatives; 2) The debiased unsupervised objective
reduces class-dependent prediction bias and exploits
reliable supervision from unlabeled examples, facilitating
classifier training across different classes; and
3) The selective prototypical alignment module promotes
compact intra-class representations and clear inter-class
separation while avoiding unreliable prototype attraction
based on uncertain pseudo-labels. As a result, our method has shown superior performance to various state-of-the-art MPU learning methods on diverse datasets.

\bibliographystyle{IEEEtran}
\bibliography{main}

@inproceedings{DBLP:conf/ecml/LiL05,
  author       = {Xiaoli Li and
                  Bing Liu},
  title        = {Learning from Positive and Unlabeled Examples with Different Data
                  Distributions},
  booktitle    = {European Conference on Machine Learning},
  volume       = {3720},
  pages        = {218--229},
  year         = {2005},
  doi          = {10.1007/11564096\_24},
  bibsource    = {dblp computer science bibliography, https://dblp.org}
}

@inproceedings{DBLP:conf/icml/PlessisNS15,
  author       = {Marthinus Christoffel du Plessis and
                  Gang Niu and
                  Masashi Sugiyama},
  title        = {Convex Formulation for Learning from Positive and Unlabeled Data},
  booktitle    = {International Conference on Machine Learning},
  volume       = {37},
  pages        = {1386--1394},
  year         = {2015},
  bibsource    = {dblp computer science bibliography, https://dblp.org}
}

@inproceedings{DBLP:conf/nips/KiryoNPS17,
  author       = {Ryuichi Kiryo and
                  Gang Niu and
                  Marthinus Christoffel du Plessis and
                  Masashi Sugiyama},
  title        = {Positive-Unlabeled Learning with Non-Negative Risk Estimator},
  booktitle    = {Advances in Neural Information Processing Systems},
  volume={30},
  pages        = {1675--1685},
  year         = {2017},
}

@inproceedings{DBLP:conf/ijcai/ShiPYG18,
  author       = {Hong Shi and
                  Shaojun Pan and
                  Jian Yang and
                  Chen Gong},
  title        = {Positive and Unlabeled Learning via Loss Decomposition and Centroid
                  Estimation},
  booktitle    = {International Joint Conference on Artificial Intelligence},
  pages        = {2689--2695},
  year         = {2018},
  doi          = {10.24963/ijcai.2018/373},
  bibsource    = {dblp computer science bibliography, https://dblp.org}
}

@article{DBLP:journals/pami/GongSLZYT21,
  author       = {Chen Gong and
                  Hong Shi and
                  Tongliang Liu and
                  Chuang Zhang and
                  Jian Yang and
                  Dacheng Tao},
  title        = {Loss Decomposition and Centroid Estimation for Positive and Unlabeled
                  Learning},
  journal      = {IEEE Transactions on Pattern Analysis and Machine Intelligence},
  volume       = {43},
  number       = {3},
  pages        = {918--932},
  year         = {2021},
  doi          = {10.1109/TPAMI.2019.2941684},
  bibsource    = {dblp computer science bibliography, https://dblp.org}
}

@article{DBLP:journals/tnn/GongLYT19,
  author       = {Chen Gong and
                  Tongliang Liu and
                  Jian Yang and
                  Dacheng Tao},
  title        = {Large-Margin Label-Calibrated Support Vector Machines for Positive
                  and Unlabeled Learning},
  journal      = {IEEE Transactions on Neural Networks and Learning Systems},
  volume       = {30},
  number       = {11},
  pages        = {3471--3483},
  year         = {2019},
  doi          = {10.1109/TNNLS.2019.2892403},
  bibsource    = {dblp computer science bibliography, https://dblp.org}
}

@article{DBLP:journals/pami/SansoneNZ19,
  author       = {Emanuele Sansone and
          Francesco G. B. De Natale and
          Zhi-Hua Zhou},
  title        = {Efficient Training for Positive Unlabeled Learning},
  journal      = {IEEE Transactions on Pattern Analysis and Machine Intelligence},
  volume       = {41},
  number       = {11},
  pages        = {2584--2598},
  year         = {2019},
  doi          = {10.1109/TPAMI.2018.2860995},
  bibsource    = {dblp computer science bibliography, https://dblp.org}
}

@article{DBLP:journals/pami/GongWLHYYT22,
  author = {Chen Gong and
          Qizhou Wang and
          Tongliang Liu and
          Bo Han and
          Jane You and
          Jian Yang and
          Dacheng Tao},
  title        = {Instance-Dependent Positive and Unlabeled Learning With Labeling Bias
                  Estimation},
  journal      = {IEEE Transactions on Pattern Analysis and Machine Intelligence},
  volume       = {44},
  number       = {8},
  pages        = {4163--4177},
  year         = {2022},
  doi          = {10.1109/TPAMI.2021.3061456},
  bibsource    = {dblp computer science bibliography, https://dblp.org}
}

@inproceedings{DBLP:conf/icml/ChenCCYG0W20,
  author       = {Xuxi Chen and
                  Wuyang Chen and
                  Tianlong Chen and
                  Ye Yuan and
                  Chen Gong and
                  Kewei Chen and
                  Zhangyang Wang},
  title        = {{Self-PU}: Self Boosted and Calibrated Positive-Unlabeled Training},
  booktitle    = {International Conference on Machine Learning},
  volume       = {119},
  pages        = {1510--1519},
  year         = {2020},
  bibsource    = {dblp computer science bibliography, https://dblp.org}
}

@article{DBLP:journals/tgrs/LiGE11,
  author       = {Wenkai Li and
                  Qinghua Guo and
                  Charles Elkan},
  title        = {A Positive and Unlabeled Learning Algorithm for One-Class Classification
                  of Remote-Sensing Data},
  journal      = {IEEE Transactions on Geoscience and Remote Sensing},
  volume       = {49},
  number       = {2},
  pages        = {717--725},
  year         = {2011},
  doi          = {10.1109/TGRS.2010.2058578},
  bibsource    = {dblp computer science bibliography, https://dblp.org}
}

@article{DBLP:journals/tmm/ZhangWMTY19,
  author       = {Jiaqi Zhang and
                  Zhenzhen Wang and
                  Jingjing Meng and
                  Yap{-}Peng Tan and
                  Junsong Yuan},
  title        = {Boosting Positive and Unlabeled Learning for Anomaly Detection With
                  Multi-Features},
  journal      = {IEEE Transactions on Multimedia},
  volume       = {21},
  number       = {5},
  pages        = {1332--1344},
  year         = {2019},
  doi          = {10.1109/TMM.2018.2871421},
  bibsource    = {dblp computer science bibliography, https://dblp.org}
}

@inproceedings{DBLP:conf/nips/PlessisNS14,
  author       = {Marthinus Christoffel du Plessis and
                  Gang Niu and
                  Masashi Sugiyama},
  title        = {Analysis of Learning from Positive and Unlabeled Data},
  booktitle    = {Advances in Neural Information Processing Systems},
  volume={27},
  pages        = {703--711},
  year         = {2014},
}

@inproceedings{DBLP:conf/icml/LiuLYL02,
  author       = {Bing Liu and
                  Wee Sun Lee and
                  Philip S. Yu and
                  Xiaoli Li},
  title        = {Partially Supervised Classification of Text Documents},
  booktitle    = {International Conference on Machine Learning},
  pages        = {387--394},
  year         = {2002},
  bibsource    = {dblp computer science bibliography, https://dblp.org}
}

@article{DBLP:journals/tkde/YuHC04,
  author       = {Hwanjo Yu and
                  Jiawei Han and
                  Kevin Chen{-}Chuan Chang},
  title        = {{PEBL:} {Web} Page Classification without Negative Examples},
  journal      = {IEEE Transactions on Knowledge and Data Engineering},
  volume       = {16},
  number       = {1},
  pages        = {70--81},
  year         = {2004},
  doi          = {10.1109/TKDE.2004.1264823},
  bibsource    = {dblp computer science bibliography, https://dblp.org}
}

@inproceedings{DBLP:conf/icml/HsiehNS19,
  author       = {Yu{-}Guan Hsieh and
                  Gang Niu and
                  Masashi Sugiyama},
  title        = {Classification from Positive, Unlabeled and Biased Negative Data},
  booktitle    = {International Conference on Machine Learning},
  volume       = {97},
  pages        = {2820--2829},
  year         = {2019},
  bibsource    = {dblp computer science bibliography, https://dblp.org}
}

@article{DBLP:journals/isci/CarnevaliRML21,
  author       = {Julio C{\'{e}}sar Carnevali and
                  Rafael Geraldeli Rossi and
                  Evangelos E. Milios and
                  Alneu de Andrade Lopes},
  title        = {A Graph-Based Approach for Positive and Unlabeled Learning},
  journal      = {Information Sciences},
  volume       = {580},
  pages        = {655--672},
  year         = {2021},
  doi          = {10.1016/j.ins.2021.08.099},
  bibsource    = {dblp computer science bibliography, https://dblp.org}
}

@inproceedings{DBLP:conf/iclr/KatoTH19,
  author       = {Masahiro Kato and
                  Takeshi Teshima and
                  Junya Honda},
  title        = {Learning from Positive and Unlabeled Data with a Selection Bias},
  booktitle    = {International Conference on Learning Representations},
  year         = {2019},
  bibsource    = {dblp computer science bibliography, https://dblp.org}
}

@inproceedings{DBLP:conf/cvpr/ZhaoXJWH22,
  author       = {Yunrui Zhao and
                  Qianqian Xu and
                  Yangbangyan Jiang and
                  Peisong Wen and
                  Qingming Huang},
  title        = {{Dist-PU}: Positive-Unlabeled Learning from a Label Distribution Perspective},
  booktitle    = {IEEE/CVF Conference on Computer Vision and Pattern Recognition},
  pages        = {14441--14450},
  year         = {2022},
  doi          = {10.1109/CVPR52688.2022.01406},
  bibsource    = {dblp computer science bibliography, https://dblp.org}
}

@techreport{krizhevsky2009learning,
author = {Alex Krizhevsky},
year = {2009},
title = {Learning Multiple Layers of Features from Tiny Images},
institution = {University of Toronto}
}

@inproceedings{netzer2011reading,
  title={Reading Digits in Natural Images with Unsupervised Feature Learning},
  booktitle={NIPS Workshop on Deep Learning and Unsupervised Feature Learning},
  author={Netzer, Yuval and Wang, Tao and Coates, Adam and Bissacco, Alessandro and Wu, Bo and Ng, Andrew Y},
  year={2011}
}

@inproceedings{DBLP:conf/cvpr/HeZRS16,
  author       = {Kaiming He and
                  Xiangyu Zhang and
                  Shaoqing Ren and
                  Jian Sun},
  title        = {Deep Residual Learning for Image Recognition},
  booktitle    = {IEEE Conference on Computer Vision and Pattern Recognition},
  pages        = {770--778},
  year         = {2016},
  doi          = {10.1109/CVPR.2016.90},
  bibsource    = {dblp computer science bibliography, https://dblp.org}
}

@inproceedings{DBLP:conf/nips/HammoudehL20,
  author       = {Zayd Hammoudeh and
                  Daniel Lowd},
  title        = {Learning from Positive and Unlabeled Data with Arbitrary Positive Shift},
  booktitle    = {Advances in Neural Information Processing Systems},
  volume={33},
  year         = {2020},
}

@article{van2008visualizing,
  title={Visualizing Data Using {t-SNE}},
  author={van der Maaten, Laurens and Hinton, Geoffrey},
  journal={Journal of Machine Learning Research},
  volume={9},
  number={86},
  pages={2579--2605},
  year={2008}
}

@article{shunxiang2023building,
  author       = {Shunxiang Zhang and
                  Aoqiang Zhu and
                  Guangli Zhu and
                  Zhongliang Wei and
                  Kuan{-}Ching Li},
  title        = {Building Fake Review Detection Model Based on Sentiment Intensity
                  and {PU} Learning},
  journal      = {IEEE Transactions on Neural Networks and Learning Systems},
  volume       = {34},
  number       = {10},
  pages        = {6926--6939},
  year         = {2023},
}

@article{DBLP:journals/corr/abs-1708-07747,
  author       = {Han Xiao and
                  Kashif Rasul and
                  Roland Vollgraf},
  title        = {{Fashion-MNIST}: {A} Novel Image Dataset for Benchmarking Machine Learning
                  Algorithms},
  journal={arXiv preprint arXiv:1708.07747},
  year         = {2017},
}

@inproceedings{DBLP:conf/nips/WangWGLC23,
  author       = {Xinrui Wang and
                  Wenhai Wan and
                  Chuanxing Geng and
                  Shaoyuan Li and
                  Songcan Chen},
  title        = {Beyond Myopia: Learning from Positive and Unlabeled Data through Holistic
                  Predictive Trends},
  booktitle    = {Advances in Neural Information Processing Systems},
  volume={36}, 
  pages={67589--67602},
  year         = {2023},
}

@inproceedings{DBLP:conf/cvpr/WangWLY22,
  author       = {Xudong Wang and
                  Zhirong Wu and
                  Long Lian and
                  Stella X. Yu},
  title        = {Debiased Learning from Naturally Imbalanced Pseudo-Labels},
  booktitle    = {IEEE/CVF Conference on Computer Vision and Pattern Recognition},
  pages        = {14627--14637},
  year         = {2022},
}

@article{DBLP:journals/tmi/ZhouGWPHQ25,
  author       = {Jun Zhou and
                  Bingchen Gao and
                  Kai Wang and
                  Jialun Pei and
                  Pheng{-}Ann Heng and
                  Jing Qin},
  title        = {Landmark-Free Preoperative-to-Intraoperative Registration in Laparoscopic
                  Liver Resection},
  journal      = {{IEEE} Transactions on Medical Imaging},
  volume       = {44},
  number       = {11},
  pages        = {4350--4362},
  year         = {2025},
}

@article{DBLP:journals/tnn/YuanGTY25,
  author       = {Botai Yuan and
                  Chen Gong and
                  Dacheng Tao and
                  Jie Yang},
  title        = {Weighted Contrastive Learning With Hard Negative Mining for Positive
                  and Unlabeled Learning},
  journal      = {{IEEE} Transactions on Neural Networks and Learning Systems},
  volume       = {36},
  number       = {6},
  pages        = {10515--10529},
  year         = {2025},
}

@article{DBLP:journals/pami/JiangXZYWCH23,
  author       = {Yangbangyan Jiang and
                  Qianqian Xu and
                  Yunrui Zhao and
                  Zhiyong Yang and
                  Peisong Wen and
                  Xiaochun Cao and
                  Qingming Huang},
  title        = {Positive-Unlabeled Learning With Label Distribution Alignment},
  journal      = {IEEE Transactions on Pattern Analysis and Machine Intelligence},
  volume       = {45},
  number       = {12},
  pages        = {15345--15363},
  year         = {2023},
}

@inproceedings{DBLP:conf/ijcai/XuX0T17,
  author       = {Yixing Xu and
                  Chang Xu and
                  Chao Xu and
                  Dacheng Tao},
  title        = {Multi-Positive and Unlabeled Learning},
  booktitle    = {International Joint Conference on
                  Artificial Intelligence},
  pages        = {3182--3188},
  year         = {2017},
}

@inproceedings{DBLP:conf/icdm/ShuLY020,
  author       = {Senlin Shu and
                  Zhuoyi Lin and
                  Yan Yan and
                  Li Li},
  title        = {Learning from Multi-Class Positive and Unlabeled Data},
  booktitle    = {{IEEE} International Conference on Data Mining},
  pages        = {1256--1261},
  year         = {2020},
}

@inproceedings{DBLP:conf/wsdm/Li0YX25,
  author       = {Zhongnian Li and
                  Meng Wei and
                  Peng Ying and
                  Xinzheng Xu},
  title        = {{ESA:} {Example} Sieve Approach for Multi-Positive and Unlabeled Learning},
  booktitle    = {{ACM} International Conference on Web
                  Search and Data Mining},
  pages        = {439--447},
  year         = {2025},
}

@techreport{le2015tiny,
  title={Tiny {ImageNet} visual recognition challenge},
  author={Ya Le and Xuan Yang},
  institution={Stanford University},
  type={CS231n Course Project Report},
  year={2015}
}

@inproceedings{DBLP:conf/iccv/00100S023,
  author       = {Zekun Li and
                  Lei Qi and
                  Yinghuan Shi and
                  Yang Gao},
  title        = {{IOMatch}: Simplifying Open-Set Semi-Supervised Learning with Joint Inliers and Outliers Utilization},
  booktitle    = {International Conference on Computer Vision},
  pages        = {15824--15833},
  publisher    = {{IEEE}},
  year         = {2023},
}

@inproceedings{DBLP:conf/eccv/WallinSKH24,
  author       = {Erik Wallin and
                  Lennart Svensson and
                  Fredrik Kahl and
                  Lars Hammarstrand},
  title        = {{ProSub}: Probabilistic Open-Set Semi-supervised Learning with Subspace-Based
                  Out-of-Distribution Detection},
  booktitle    = {European Conference on Computer Vision},
  volume       = {15119},
  pages        = {129--147},
  publisher    = {Springer},
  year         = {2024},
}

@inproceedings{DBLP:conf/eccv/WangXHMXY24,
  author       = {Zerun Wang and
                  Liuyu Xiang and
                  Lang Huang and
                  Jiafeng Mao and
                  Ling Xiao and
                  Toshihiko Yamasaki},
  title        = {{SCOMatch}: Alleviating Overtrusting in Open-Set Semi-supervised Learning},
  booktitle    = {European Conference on Computer Vision},
  volume       = {15109},
  pages        = {217--233},
  publisher    = {Springer},
  year         = {2024},
}

@inproceedings{han2026paf,
  title={{PAF}: Perturbation-Aware Filtering for Open-Set Semi-Supervised Learning},
  author={Han, Yinan and Jiang, Qing-Yuan},
  booktitle={IEEE/CVF Conference on Computer Vision and Pattern Recognition},
  pages={24803--24812},
  year={2026}
}

@article{lecun1998gradient,
  title={Gradient-based learning applied to document recognition},
  author={LeCun, Yann and Bottou, L{\'e}on and Bengio, Yoshua and Haffner, Patrick},
  journal={Proceedings of the IEEE},
  volume={86},
  number={11},
  pages={2278--2324},
  year={1998},

}

@inproceedings{DBLP:conf/iclr/LoshchilovH19,
  author       = {Ilya Loshchilov and
                  Frank Hutter},
  title        = {Decoupled Weight Decay Regularization},
  booktitle    = {International Conference on Learning Representations},
  publisher    = {OpenReview.net},
  year         = {2019},
}

@inproceedings{DBLP:journals/corr/abs-1710-09412,
  author       = {Hongyi Zhang and
                  Moustapha Ciss{\'{e}} and
                  Yann N. Dauphin and
                  David Lopez{-}Paz},
  title        = {{mixup}: Beyond Empirical Risk Minimization},
  booktitle    = {International Conference on Learning Representations},
  year         = {2018},
}

@inproceedings{DBLP:conf/nips/LiDWLQG25,
  author       = {Ximing Li and
                  Yuanchao Dai and
                  Bing Wang and
                  Changchun Li and
                  Jianfeng Qu and
                  Renchu Guan},
  title        = {Balancing Positive and Negative Classification Error Rates in Positive-Unlabeled
                  Learning},
  booktitle    = {Advances in Neural Information Processing Systems },
  volume={38}, 
  pages={81467--81490},
  year         = {2025},
}

@inproceedings{DBLP:conf/emnlp/JungW24,
  author       = {Hoin Jung and
                  Xiaoqian Wang},
  title        = {Fairness-Aware Online Positive-Unlabeled Learning},
  booktitle    = {Conference on Empirical Methods in Natural
                  Language Processing},
  pages        = {170--185},
  year         = {2024},
}

@article{sun2026reconstruction,
  title={Reconstruction-Contrast Coupling Learning for Open-Set Semi-Supervised Hyperspectral Image Classification},
  author={Sun, Hao and Chen, Renyi and Chen, Yong and Chen, Wenjing and Xie, Wei and Lu, Xiaoqiang},
  journal={IEEE Transactions on Image Processing},
  volume={35},
  pages={5032--5047},
  year={2026}
}

@article{sun2025class,
  title={Class-aware consistency learning for open-set semi-supervised hyperspectral image classification},
  author={Sun, Hao and Chen, Renyi and Yin, Zihao and Yao, Huaxiong and Chen, Yaxiong and Xie, Wei and Feng, Guirong and Lu, Xiaoqiang},
  journal={IEEE Transactions on Geoscience and Remote Sensing},
  volume={63},
  pages={1--15},
  year={2025},
  publisher={IEEE}
}

@inproceedings{li2025towards,
  title={Towards realistic semi-supervised medical image classification},
  author={Li, Wenxue and Ju, Lie and Tang, Feilong and Xia, Peng and Xiong, Xinyu and Hu, Ming and Zhu, Lei and Ge, Zongyuan},
  booktitle={{AAAI} Conference on Artificial Intelligence},
  volume={39},
  number={5},
  pages={4968--4976},
  year={2025}
}

@article{yang2024robust,
  title={Robust semi-supervised learning by wisely leveraging open-set data},
  author={Yang, Yang and Jiang, Nan and Xu, Yi and Zhan, De-Chuan},
  journal={IEEE Transactions on Pattern Analysis and Machine Intelligence},
  volume={46},
  number={12},
  pages={8334--8347},
  year={2024},
  publisher={IEEE}
}

@inproceedings{wallin2024improving,
  title={Improving open-set semi-supervised learning with self-supervision},
  author={Wallin, Erik and Svensson, Lennart and Kahl, Fredrik and Hammarstrand, Lars},
  booktitle={IEEE/CVF Winter Conference on Applications of Computer Vision},
  pages={2345--2354},
  year={2024},
  organization={IEEE}
}

@inproceedings{ma2023rethinking,
  title={Rethinking safe semi-supervised learning: Transferring the open-set problem to a close-set one},
  author={Ma, Qiankun and Gao, Jiyao and Zhan, Bo and Guo, Yunpeng and Zhou, Jiliu and Wang, Yan},
  booktitle={International Conference on Computer Vision},
  pages={16324--16333},
  year={2023},
  organization={IEEE}
}

\vfill

\end{document}